%% file: main.tex
\pdfoutput=1
\documentclass[11pt]{article}
\newif\ifreview
\ifdefined\REVIEWCOPY
  \reviewtrue
\else
  \reviewfalse
\fi

\usepackage[a4paper,margin=25mm]{geometry}
\usepackage[T1]{fontenc}
\usepackage{amsmath}
\usepackage{newtxtext,newtxmath}
\usepackage{graphicx}
\usepackage[font=small,labelfont=bf]{caption}
\usepackage{booktabs}
\usepackage[detect-all]{siunitx}
\usepackage{xcolor}
\usepackage{tikz}
\usetikzlibrary{arrows.meta}
\usepackage[numbers,sort&compress]{natbib}
\setcitestyle{open={},close={},citesep={,}}

\usepackage{url}
\usepackage[hidelinks]{hyperref}
\hypersetup{pdftitle={When Two Wrongs Almost Make a Right: Systematic Errors in the KITTI Odometry Benchmark}, pdfauthor={Jos\'e Luis Blanco-Claraco}}
\usepackage[capitalize,nameinlink]{cleveref}
\usepackage{setspace}
\usepackage{lineno}
\ifreview
  \linenumbers
\fi

\crefname{figure}{Figure}{Figures}
\Crefname{figure}{Figure}{Figures}

\title{When Two Wrongs Almost Make a Right:\\ Systematic Errors in the KITTI Odometry Benchmark}
\author{Jos\'e Luis Blanco-Claraco\\[2pt]
\small Department of Engineering and CIESOL, University of Almer\'ia, Spain\\
\small \texttt{jlblanco@ual.es}}
\date{}

\begin{document}

\maketitle

\input{sections/abstract}
\input{sections/introduction}
\input{sections/related}
\input{sections/law}
\input{sections/azimuth}
\input{sections/reference}
\input{sections/sum}
\input{sections/discussion}

\bibliographystyle{IEEEtranN}
{\raggedright\bibliography{refs}}

\clearpage
\appendix
\input{sections/appendix}

\end{document}

%% file: sections/abstract.tex
\begin{abstract}
Fifteen years after it was recorded, KITTI still ranks odometry methods, with top ones fighting for hundredths of a percent. This work shows that its data carry small systematic errors that are larger than those differences, and we give a correction for
each. (1)~The azimuth that its LiDAR reports is off by about 0.035\,deg. We read it from the clouds alone,
in streets driven in both directions, and find the same value twenty months later in KITTI-360, which was
recorded with the same LiDAR. (2)~The published rotation between the GPS/INS and the LiDAR is off by about 0.3\,deg in yaw. (3)~The
ground truth projects the coordinates of an ellipsoid as if the Earth were a sphere, hence its distances are 0.19\% short from east to west and
0.10\% long from north to south. (4)~Where the receiver lacked RTK corrections, the ground truth jumps, while in 14 outages of 1.5 to \SI{1.9}{s} it is a plain interpolation. (5)~The motion
compensation of the published LiDAR scans takes a whole number of GPS/INS samples, which adds noise. Regarding the first error, we
prove that an azimuth error turns the estimate by that error for every mean range of the points traveled, and that,
with evenly spread points, only its once-per-turn term along the direction of travel does so. This law predicts 25 to 30\,deg/km per degree from single
scans, while seven odometry methods, with and without an IMU, give 19 to 27. Correcting the azimuth removes 30\% of their absolute position error (geometric mean of 51 runs), and
the opposite correction increases it by 60\%. However, the errors partly compensate each other: with the azimuth alone, the score of
the benchmark gets worse. With the first three corrected, the translation error of four methods falls from 0.44--0.57\% to 0.35--0.50\%, and
from 0.32--0.40\% to 0.16--0.29\% on the segments with good GPS (reported accuracy better than \SI{10}{cm}). We release the corrections and the tools.

\medskip
\noindent\textbf{Keywords:} KITTI, LiDAR odometry, benchmarking, ground truth, calibration, encoder, map projection
\end{abstract}

%% file: sections/introduction.tex
\section{Introduction}
\label{sect:intro}

The KITTI odometry benchmark \citep{geiger2012kitti} was recorded in the autumn of 2011, and it is still where new
odometry methods are compared. Its table is ordered by one number, the relative translation error in percent, and at its
top the methods that use a LiDAR differ by hundredths of a percent. At that level, small errors in the data become relevant, including those of the
sensor, of its calibration, and of the ground truth against which the methods are scored.

One such error is well known. The beams of KITTI's LiDAR, a Velodyne HDL-64E, are reported about 0.2\,deg too low, and
several LiDAR odometry papers and published sources add that angle when they load the scans \citep{deschaud2018imls,dellenbach2022ct,vizzo2023kissicp}. This article looks for additional errors, as far as we know, not reported yet in the literature. In particular, even with the elevation corrected, the trajectories estimated by all the methods that we ran still turn slowly to the right, by
0.3 to 1.4\,deg per kilometer. While looking for the origin of that drift, we found four more systematic errors, and measured two others that were known only in part
(see \cref{tab:errors}).

\begin{table}[t]
\centering
\caption{Small systematic errors of the KITTI odometry benchmark. The first one was already known, while this article measures the others and gives their corrections.}
\label{tab:errors}
\scriptsize
\setlength{\tabcolsep}{4pt}
\begin{tabular}{@{}p{0.23\linewidth}p{0.17\linewidth}p{0.23\linewidth}p{0.27\linewidth}@{}}
\toprule
Error & Size & Effect & Correction \\
\midrule
Elevation of the LiDAR's beams (known) & 0.20\,deg & the path bends against gravity & add 0.205\,deg to every beam \\
\addlinespace
Azimuth of the LiDAR, once per turn (\cref{sect:azimuth}) & 0.035\,deg & the path turns to the right, 0.9\,deg/km & add $c\cos\alpha$ to the azimuth $\alpha$ of each point, $c=+0.033$\,deg \\
\addlinespace
Yaw of the GPS/INS to LiDAR calibration (\cref{sect:reference.yaw}) & 0.3\,deg & up to 0.5\% of translation error & turn the motion in the LiDAR frame by $-0.3$\,deg \\
\addlinespace
Map projection of the ground truth (\cref{sect:reference.projection}) & $-0.19$\% east-west, $+0.10$\% north-south & 0.10\% of translation error for a perfect odometry & multiply eastings by 1.0019 and northings by 0.9990 \\
\addlinespace
Ground truth without RTK (\cref{sect:reference.rtk}) & 0.1 to \SI{2}{m} within one second & up to 35\% of a sequence & keep the segments with good GPS, by the accuracy that it reports \\
\addlinespace
Outages of the GPS/INS, filled by interpolation (\cref{sect:reference.outages}) & 14, of 1.5 to \SI{1.9}{s} & 0.018 points of translation error, in three methods & leave out the segments that start or end in one; list given \\
\addlinespace
Motion compensation of the published scans (\cref{sect:reference.deskew}) & $-4$ or $+6$\% of the motion in a scan & noise at high speed & use the raw scans \\
\bottomrule
\end{tabular}
\end{table}

None of these errors is large, but each of them is comparable to the differences between the methods of the table, and they affect every method. Moreover, two of these wrongs almost make a right: the azimuth
error turns the path to the right, while the yaw error of the calibration makes that turn cost less in the score of the benchmark. Correcting only the first, the score gets
\emph{worse}, although the trajectory gets better. Therefore, a method tuned on the published score is also tuned, in part, to these errors.

To sum up, the key contributions of this work are:
\begin{itemize}
\item A law, together with its proof, for how a small angular error of a LiDAR turns its odometry, namely by that error for every mean range traveled. Among all the harmonics of an azimuth error, the one mainly responsible for this effect is
the once-per-turn term along the direction of travel (\cref{sect:law}). Computed from single LiDAR scans, the law predicts the measured effect
(\cref{sect:azimuth.gain}).
\item The measurement of the azimuth error of KITTI's LiDAR from its clouds, without any odometry, its correction in seven odometry setups with both signs, and the finding of the same error in KITTI-360, which we
show was recorded with the same LiDAR (\cref{sect:azimuth}).
\item The measurement of four errors of the ground truth, each of them checked with a source other than the LiDAR odometry: (i) the camera for the yaw of the calibration, (ii) the velocity of the GPS/INS for the map projection, (iii) the accuracy
that the GPS/INS reports for the stretches without RTK, and (iv) its time stamps and a camera for its outages (\cref{sect:reference}).
\item An analysis of what these errors add up to in the score of the benchmark, together with recommendations on how to evaluate on KITTI without them (\cref{sect:sum}).
\end{itemize}

The rest of this paper is structured as follows. \Cref{sect:related} provides an overview of related works. Then, \cref{sect:law} presents the relationship between a small angular error and the turn of an odometry, which is used in \cref{sect:azimuth} to
study the azimuth error of KITTI's LiDAR. Next, \cref{sect:reference} addresses the errors of the ground truth and of the published scans, and \cref{sect:sum} quantifies their joint effect. Finally, the results and their limits are
discussed in \cref{sect:discussion}, and we end with some brief conclusions in \cref{sect:conclusion}.

%% file: sections/related.tex
\section{Related work}
\label{sect:related}

This section reviews previous works on the elevation error of KITTI's LiDAR, azimuth errors, other biases of the sensor that lead to drift, and the ground truth of KITTI.

\emph{KITTI's elevation.} The correction of the elevation was found by tuning odometry: 0.22\,deg in IMLS-SLAM \citep{deschaud2018imls} and
0.205\,deg in CT-ICP and KISS-ICP \citep{dellenbach2022ct,vizzo2023kissicp}. More recently, two preprints have explained it as an offset common to all the beams, which turns flat ground into a shallow cone and hence
bends the trajectory. Ours \citep{blanco2026bend} estimates this offset on eight LiDAR units from the accelerometer of the recording itself, and gives $+0.202\pm0.014$\,deg on KITTI's raw recordings.
LEVEL \citep{zhong2026level}, independent and posted days later, estimates it from the shape of the ground in single LiDAR scans or from two runs of an odometry, and gives 0.200 to
0.202\,deg with two odometries and 0.088 to 0.163\,deg with four others. Interestingly, LEVEL also reports that the yaw drift of its odometries does not respond to the elevation, and leaves it as an open question. The azimuth error studied here is one cause of such a drift.
A later work by the author of LEVEL and two others \citep{zhong2026gravity} calibrates this angle with gravity for each odometry, and levels its output online. In that work, the angle depends on the method by an amount that changes with the LiDAR: four odometry methods need from 0.065 to 0.135\,deg on an OS1-128, but from 0.065 to 0.070\,deg on an Alpha Prime.

\emph{Azimuth errors.} An encoder ring mounted off its axis gives an angular error with one period per turn, whose
amplitude is the offset over the radius of the ring, while a tilted one gives two periods. Both terms are standard in the calibration
of terrestrial laser scanners \citep{chow2013improvements,muralikrishnan2015volumetric}, and the first one was measured at 0.008\,deg on one of
them \citep{chow2010trimble}. Regarding spinning multi-beam LiDARs, these terms have been modeled in patents
\citep{song2019angle,yan2026encoder}, including one that estimates both while the vehicle drives \citep{liu2023intrinsic}, and at least one commercial program for
mobile mapping corrects the first one \citep{phoenix2025encoder}. However, reports of the error itself are few: a term with \emph{two} periods per turn on
two HDL-64E, marginally significant \citep{glennie2011temporal}, and residuals of an OS1-64 that may follow the encoder angle
\citep{glennie2020accuracy}. Existing calibrations of the HDL-64E, either static \citep{glennie2010hdl64,muhammad2010calibration,atanacio2011lidar} or from a moving vehicle \citep{glennie2012kinematic,levinson2014unsupervised}, take the encoder angle as exact, and
the constant azimuth offsets of the lasers cannot be told from the yaw of the mounting \citep{glennie2012kinematic}. The step from the encoder to the shape of a map has been described in words, namely, that an offset encoder could make a straight
corridor look consistently curved \citep{lu2025lidar}.
What is missing, to our knowledge, is the measurement: the size of this
error in the LiDAR of a public dataset, and how much it turns the heading of odometry. This article provides both, together with the law that relates them.

\emph{Other biases of the sensor and drift.} The range error at grazing incidence has been shown to bend the map of a straight tunnel to the side of
the nearer wall, in a repeatable way \citep{laconte2019bias}, while the azimuth error turns it to a side that depends only on the sensor. As for an optical center off the
axis of rotation \citep{zhang2021intrinsic}, it shifts the points sideways by a fixed distance, which does not turn the
trajectory (see \cref{sect:law}). On the other hand, \citet{tang2018bias} learn from the ground truth, including that of KITTI, a correction of the bias of a
LiDAR odometry in height, pitch and roll, while leaving the heading as it is.

\emph{KITTI's ground truth.} It is the output of a satellite and inertial navigation unit (GPS/INS) with real-time kinematic (RTK) corrections, whose errors are given as below \SI{5}{cm} under open sky \citep{geiger2012kitti}.
Its authors show stretches without corrections, and mention that short outages of the unit are interpolated in the raw data \citep{geiger2013vision}. It is also common knowledge that sequence 08 has a poor ground truth. In this line, a public dataset re-aligns the tracks of five sequences to satellite
images, and reports mean errors of 2.1 to \SI{4.3}{m} in the original ones \citep{kitticorrected}. Public software projects have reported a constant yaw of about 0.3\,deg between the LiDAR and the ground truth, with several explanations
\citep{calibrex2026kitti}. However, we are not aware of an earlier report of the error of its map projection, which is shared by the common tools to read KITTI and KITTI-360.

%% file: sections/law.tex
\section{How a small angular error turns an odometry}
\label{sect:law}

This section describes how a small angular error of the LiDAR affects the estimated trajectory, and how the azimuth error can be read from the point clouds.

\subsection{The azimuth error, and one law for both angles}
\label{sect:law.law}

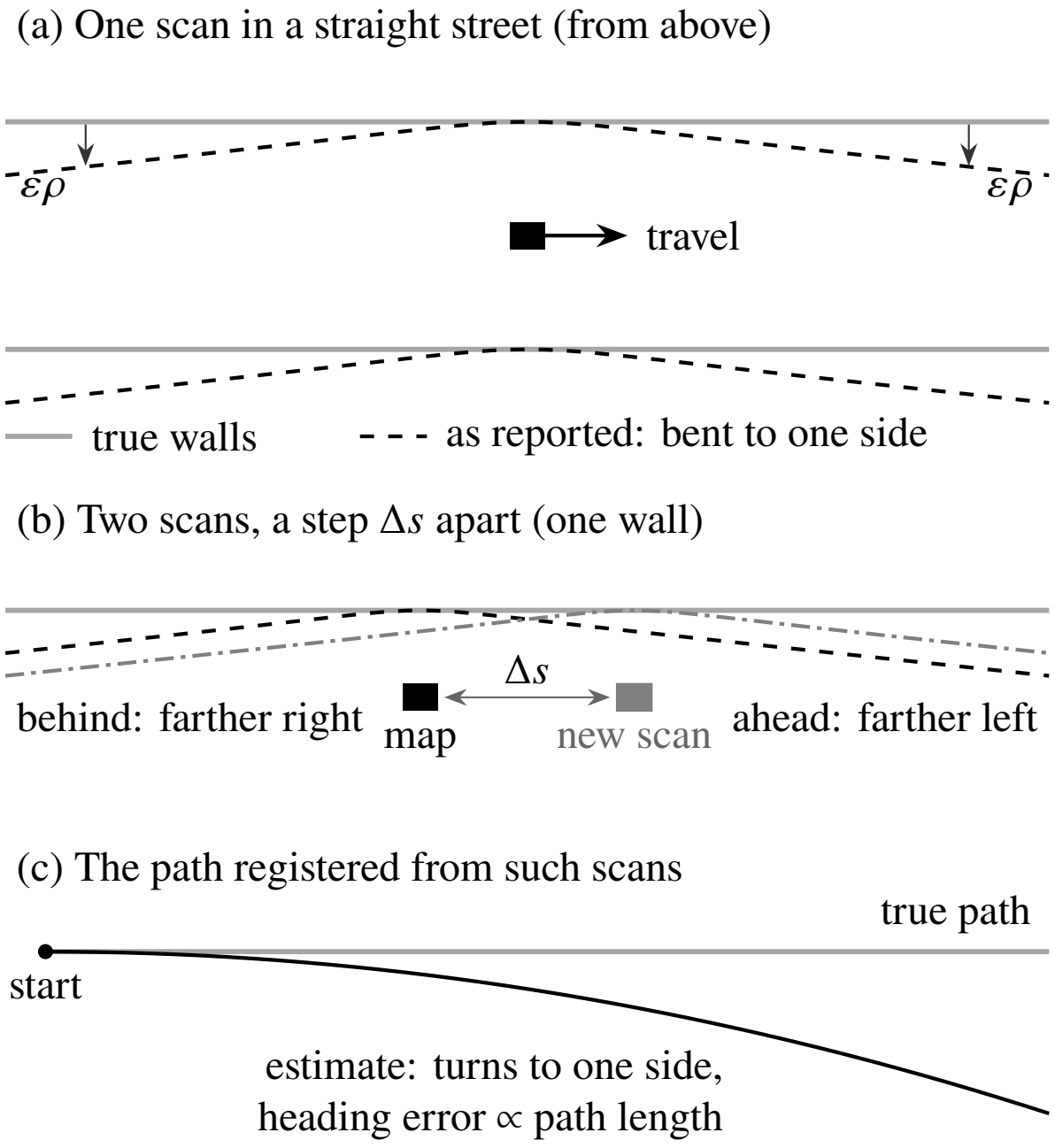
\begin{figure}[t]
\centering
\input{figs/turn}
\caption{How an azimuth error with one period per turn turns the trajectory (seen from above,
exaggerated; drawn for $c>0$, the sign of KITTI's LiDAR). (a) Points ahead and behind move to the
right by about $\varepsilon\rho$, with $\rho$ their range, hence a straight street looks bent. (b)
After a step $\Delta s$, the new LiDAR scan places the walls ahead farther to the left than the map does,
and those behind farther to the right. Aligning the scan with the map then turns its pose to the right.
(c) The turns accumulate with the length of the path.}
\label{fig:turn}
\end{figure}

The azimuth of a LiDAR return comes from the angular encoder of the spinning head. In this work, we model an error of
the reported azimuth $\alpha$ (reported minus true) as a function of the azimuth itself,
$\varepsilon(\alpha)$, the same for every beam. In particular, an encoder ring mounted off the axis of rotation gives a term with one period per turn
\citep{muralikrishnan2015volumetric}. In the following, we will work with the correction, that is, the angle to be \emph{added} to the reported one:
\begin{equation}
\alpha_\text{corr} = \alpha + c\cos\alpha + s\sin\alpha ,
\label{eq:azimuth}
\end{equation}
where $\alpha$ is measured counterclockwise from the direction of travel, such that the error is
$\varepsilon(\alpha) = -(c\cos\alpha + s\sin\alpha)$. Note that the points ahead of and behind the sensor move to
the \emph{same} side, by an amount proportional to their range, while those abeam barely move
across the street. As a result, a straight street is reported as bent, with the sensor at the bend
(see \cref{fig:turn}a). This is the counterpart, about the vertical axis, of the
shallow cone that an elevation error makes of flat ground \citep{blanco2026bend,zhong2026level}.

Next, we want to determine how fast the estimate turns. Let $\mathbf{p}=(x,y)$ be the horizontal position of a scene point
in the sensor frame, $\rho$ its range, and $\mathbf{J}$ the rotation by 90\,deg, such that the error
displaces the point by $\varepsilon(\alpha)\,\mathbf{J}\mathbf{p}$. After a step $\Delta s$ along $x$,
the same scene point is displaced by a different amount, and the registration of the new LiDAR scan absorbs
the change with a small rigid motion.

\medskip\noindent\textbf{Proposition 1 (rate of turn).} \emph{Let a scan be registered by least
squares on the point displacements, with its points balanced around the sensor
($\sum\mathbf{p}=\mathbf{0}$), and let
\begin{equation}
\bar r = \langle\rho^2\rangle / \langle\rho\rangle
\end{equation}
be the mean range of its points, weighted by range. Then, to first order in the error and in the
step,}
\begin{enumerate}
\item[(i)] \emph{the term $\varepsilon=\varepsilon_c\cos\alpha$ turns the pose by
$\Delta\psi=\varepsilon_c\,\Delta s/\bar r$, whatever the distribution of the points in azimuth;}
\item[(ii)] \emph{the term $\varepsilon=\varepsilon_s\sin\alpha$, a constant $\varepsilon$, and a sideways shift of the beams by a fixed distance do not turn it;}
\item[(iii)] \emph{if the points are spread evenly in azimuth, with ranges that do not depend on it,
no other harmonic turns it: $\Delta\psi=\varepsilon_1\Delta s/\bar r$, with
$\varepsilon_1=\frac{1}{\pi}\int_0^{2\pi}\varepsilon\cos\alpha\,d\alpha$ the first cosine coefficient of any error
$\varepsilon(\alpha)$;}
\item[(iv)] \emph{a uniform elevation error $\delta$, on flat ground seen evenly around the sensor,
tilts the pose about its lateral axis by $\Delta\theta=\delta\,\Delta s/\bar r$.}
\end{enumerate}

\noindent The proof can be found in \cref{sect:appendix.proof}. Its key idea is that the part of the change
that a rotation can absorb is, for each point,
$(\mathbf{J}\mathbf{p})\cdot\partial_x(\varepsilon\mathbf{J}\mathbf{p})=
\rho\,(\varepsilon\cos\alpha-\varepsilon'\sin\alpha)$, which equals $\rho\,\varepsilon_c$ for the cosine term
(since $\cos^2\alpha+\sin^2\alpha=1$) and zero for the sine term, point by point.

Therefore, both errors obey the same law: \emph{the estimate turns by the angular error for every $\bar r$
traveled}. Note that the rate depends neither on the speed, nor on the span of the local map, as long as it is short
in comparison to $\bar r$ (see \cref{sect:appendix.proof}). In terms of the correction, the heading drifts by
$-c/\bar r$ per unit of path. We will call \emph{gain} the change of the drift per degree of correction, that is, $1/\bar r$. For example, with $\bar r=\SI{40}{m}$ the gain is 25\,deg/km per degree, and an azimuth error of 0.035\,deg turns the heading by
0.9\,deg per kilometer and moves the end of a straight kilometer sideways by \SI{7.6}{m}.
Registrations to planes weight the points by their normals, while robust kernels and voxel filters do so by
other criteria. This changes $\bar r$, but not the mechanism. The
law is compared with the gains measured on KITTI in \cref{sect:azimuth.gain}.

The two errors differ, however, in how they can be observed:
\begin{itemize}
\item Since the elevation error is the same in every direction, the tilt that it adds depends only on
the displacement. Hence, the trajectory lies on a bowl or a dome, and \emph{a revisit does not show the error}, while
gravity does.
\item The azimuth error is fixed to the sensor, which makes the estimate of a vehicle always turn to the same
side, in proportion to the length of its path. Since the turn is about the vertical, \emph{gravity cannot show it}. For example, a layer that restores the vertical of an odometry from the accelerometer \citep{zhong2026gravity} leaves its heading as it is. However,
a revisit can show it, because a street driven in both directions gives twice the error instead of zero, and
so can a ground truth.
\end{itemize}

\subsection{Reading the azimuth error from the clouds}
\label{sect:law.clouds}

The drift of an odometry is an indirect indication of an azimuth error, since other causes can turn a
trajectory as well. The point clouds provide a direct one, if the same surfaces are seen under different azimuths.

\medskip\noindent\textbf{Proposition 2 (opposite passes).} \emph{Take two scans from the same place
with opposite headings. Every error that depends only on the scene point and on its position with respect to
the sensor, but not on the azimuth (a range offset, a bias with the incidence angle or the reflectivity, a uniform
elevation offset), displaces the point equally in both scans and cancels in their difference. So do the
constant and the even harmonics of $\varepsilon(\alpha)$. The odd harmonics count twice.}

\medskip\noindent Indeed, a scene point at azimuth $\alpha$ in the first scan is at $\alpha+\pi$ in
the second one, and the two displacements differ by
$[\varepsilon(\alpha)-\varepsilon(\alpha+\pi)]\,\mathbf{J}\mathbf{p}$. This difference cannot be absorbed by a free relative
pose, since the rotation that would do it is proportional to
$\sum\rho^2\cos\alpha$, which is zero for balanced points, and a translation moves near and far points alike.

Following this result, we take pairs of scans from streets driven in both directions and fit, for all the pairs
of a recording at once, the terms of the sensor. Each pair has its own free relative pose, in order to prevent
any drift of the odometry from entering the fit. The residuals are the distances from points to local planes, in both
directions. Apart from $c$ and $s$, the fit includes (i) a twice-per-turn term, (ii) a lateral shift of the beams, (iii) offsets of
elevation and range, and (iv) a remainder of the motion during the scan. The poses of an odometry are only used
to decide which scans to pair. The details and the tests of the tool can be found in \cref{sect:appendix.clouds}.

%% file: figs/turn.tex
% The mechanism of the heading drift, seen from above and exaggerated (error drawn at 6 deg). Gray scale only.
\begin{tikzpicture}[x=1cm,y=1cm,font=\footnotesize,>=Stealth]
  % (a) A scan in a straight street: every point ahead or behind moves to the right of the vehicle.
  \node[anchor=west] at (-3.95,1.55) {(a) One scan in a straight street (from above)};
  \foreach \w in {0.85,-0.85} {
    \draw[line width=1.1pt,black!35] (-3.9,\w) -- (3.9,\w);
    \draw[black,thick,dashed,domain=-3.9:3.9,samples=61] plot (\x,{\w-0.105*\x*\x/sqrt(\x*\x+\w*\w)});
  }
  \fill[black] (-0.13,-0.1) rectangle (0.13,0.1);
  \draw[->,thick] (0.13,0) -- (0.75,0) node[right] {travel};
  \draw[black!80,->] (3.3,0.83) -- (3.3,0.52);
  \draw[black!80,->] (-3.3,0.83) -- (-3.3,0.52);
  \node[right] at (3.3,0.33) {$\varepsilon\rho$};
  \node[left] at (-3.3,0.33) {$\varepsilon\rho$};
  \draw[line width=1.1pt,black!35] (-3.9,-1.5) -- (-3.4,-1.5) node[right,black] {true walls};
  \draw[black,thick,dashed] (-1.25,-1.5) -- (-0.75,-1.5) node[right,black] {as reported: bent to one side};
  % (b) Two scans, one step apart.
  \begin{scope}[yshift=-3.35cm]
    \node[anchor=west] at (-3.95,1.2) {(b) Two scans, a step $\Delta s$ apart (one wall)};
    \draw[line width=1.1pt,black!35] (-3.9,0.55) -- (3.9,0.55);
    \draw[black,thick,dashed,domain=-3.9:3.9,samples=61] plot (\x,{0.55-0.105*(\x+0.8)*(\x+0.8)/sqrt((\x+0.8)*(\x+0.8)+0.36)});
    \draw[black!50,thick,dash pattern=on 4pt off 1.5pt on 1pt off 1.5pt,domain=-3.9:3.9,samples=61] plot (\x,{0.55-0.105*(\x-0.8)*(\x-0.8)/sqrt((\x-0.8)*(\x-0.8)+0.36)});
    \fill[black] (-0.93,-0.2) rectangle (-0.67,0);
    \filldraw[fill=black!50,draw=black!50] (0.67,-0.2) rectangle (0.93,0);
    \node[below,black] at (-0.8,-0.2) {map};
    \node[below,black!60] at (0.8,-0.2) {new scan};
    \draw[black!60,<->] (-0.62,-0.1) -- node[above=-1pt,black] {$\Delta s$} (0.62,-0.1);
    \node[anchor=north east,align=right] at (3.95,0.0) {ahead: farther left};
    \node[anchor=north west,align=left] at (-3.95,0.0) {behind: farther right};
  \end{scope}
  % (c) The path built from such scans.
  \begin{scope}[yshift=-5.6cm]
    \node[anchor=west] at (-3.95,0.85) {(c) The path registered from such scans};
    \draw[line width=1.1pt,black!35] (-3.6,0.25) -- (3.9,0.25);
    \node[anchor=south east,black] at (3.9,0.25) {true path};
    \draw[black,thick,domain=-3.6:3.9,samples=40] plot (\x,{0.25-0.0215*(\x+3.6)*(\x+3.6)});
    \fill[black] (-3.6,0.25) circle (1.6pt) node[below=1pt] {start};
    \node[anchor=north east,black,align=right] at (1.6,-0.35) {estimate: turns to one side,\\heading error $\propto$ path length};
  \end{scope}
\end{tikzpicture}

%% file: sections/azimuth.tex
\section{The azimuth error of KITTI's LiDAR}
\label{sect:azimuth}

While the elevation of KITTI's LiDAR is routinely corrected, to our knowledge nobody has corrected its azimuth yet.
This section describes how the azimuth error of that LiDAR can be read from its clouds, evaluates its correction in seven
odometry setups with both signs, and shows that the same error is found in KITTI-360, twenty months later.

\subsection{The error in the clouds}
\label{sect:azimuth.clouds}

\begin{figure}[t]
\centering
\includegraphics{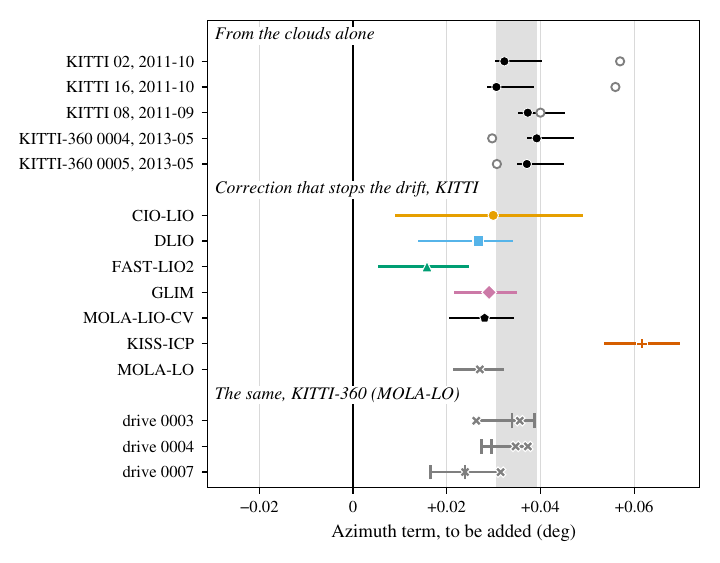}
\caption{Azimuth terms of KITTI's LiDAR. Top: values read from the clouds alone, for the cosine term (filled) and the sine term (hollow). The bars of the former are asymmetric, since these values may be low: $-0.002$\,deg, about two standard errors of the fit, and $+0.008$\,deg, the RMS difference with the more complete model. Middle: cosine correction at which
the heading drift of each setup is zero on KITTI, with its 95\% interval over sequences
(see \cref{tab:azimuth}). Bottom: the same for three drives of KITTI-360, against the attitude (crosses)
and the positions (bars) of the ground truth, for two limits of the position accuracy that the GPS/INS reports. The gray area is the
range of the cosine terms of the clouds.}
\label{fig:azvalues}
\end{figure}

Three sequences of the KITTI odometry benchmark drive a street in both directions well enough for
the fit of \cref{sect:law.clouds}: 02 and 16, recorded on 2011-10-03, and 08, recorded on
2011-09-30. They give $c=+0.032$, $+0.031$ and $+0.037$\,deg, respectively (see \cref{tab:clouds,fig:azvalues}). Although the
standard errors of the fits are near 0.001\,deg, the real uncertainty is larger, since $c$ also depends on which terms the model of the cloud has.
In particular, we have fitted a more complete model, which adds the terms with three periods per turn, a range error that grows with the incidence angle, and the
elevation, range and azimuth of each laser. It gives $c$ between 0.0395 and 0.0452\,deg in the five recordings of \cref{tab:clouds}, that is, 0.002 to 0.013\,deg more than the values in that table.
This model is probably closer to the truth, since it explains better the pairs left out of the fit, and recovers the true value in simulated streets (see \cref{sect:appendix.clouds}).
Therefore, \emph{the values of \cref{tab:clouds} may be low, by 0.002 to 0.013\,deg}. They have been kept because they are those used in our experiments. The values of the more complete model are evaluated in \cref{sect:azimuth.runs}.

\begin{figure}[t]
\centering
\includegraphics{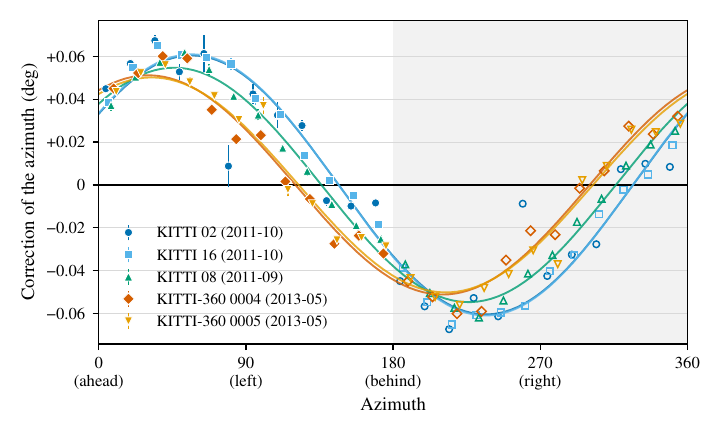}
\caption{Correction of the azimuth as a free function of the azimuth, read from the clouds of the five recordings of \cref{tab:clouds}. Filled markers are bins of 15\,deg, with their standard error. Hollow markers, in the shaded half, are the same values
with the opposite sign, half a turn later, as opposite passes define them. Curves represent one period per turn, fitted to the bins.}
\label{fig:profile}
\end{figure}

\emph{Number of periods per turn.} The model of Eq.~\eqref{eq:azimuth} assumes an error with one period per turn. In order to verify this assumption, we also fitted the azimuth error as a free function of the azimuth, in 12 bins of 15\,deg over half a turn (see \cref{fig:profile}). Note that opposite passes see
the part of the error that changes sign after half a turn, which includes any odd number of periods. It was found that a single period explains 93 to 99\% of the variance of the bins in the five recordings, while the amplitude of three
periods per turn is under 0.01\,deg in all of them. There seems to be, however, a small third harmonic. In the more complete model, its cosine term is between $-0.003$ and $-0.005$\,deg. If the shape of the error is also left free in that model, this term is between $-0.001$ and $-0.004$, and it is not distinguishable from zero on 02 (see \cref{sect:appendix.clouds}). One bin of 02, a recording with half as many pairs as the others, is off by 0.05\,deg. As a test of this fit, 0.030\,deg of cosine were added to the error of the clouds of 08, and the free profile returned $0.0299$.

The following four checks have been performed on these results:
\begin{itemize}
\item \emph{Known errors are recovered.} If 0.030\,deg are added to $c$, or to $s$, in the clouds of 08, the fit
moves by 0.0299. On a simulated world without errors, it gives $-0.0002\pm0.0002$\,deg.
\item \emph{The error does not come from the motion compensation of the benchmark.} The raw LiDAR scans of 02 and 08,
compensated by us, give $+0.031$ and $+0.036$. Compared point by point, the published compensation
differs from ours by a cosine term of $-0.0001\pm0.0008$ and $-0.0003\pm0.0004$\,deg.
\item \emph{The error does not come from the scene.} The value does not depend on the lateral distance between the two passes
($+0.0375$\,deg for passes on the same line and $+0.0368$ for passes \SI{2.2}{m} apart, on one KITTI-360 drive), which rules out an effect of
driving on one side of the street.
\item \emph{The error is common to the 64 lasers.} If fitted separately, the upper and the lower blocks of lasers
give the same $c$ within 0.005\,deg on 08 and 16, with 60 pairs each. On 02, with 29 pairs, the lower block gives
$0.000\pm0.005$\,deg and disagrees, while the upper block, which holds most of the points used, gives $+0.031$. Each laser also has a constant azimuth offset,
0.04 to 0.06\,deg RMS, which repeats between days. However, according to Proposition~1, a constant does not turn the
trajectory.
\end{itemize}
Therefore, the error belongs to the head as a whole, as an encoder mounted off its axis would give. The amplitude
of 0.05 to 0.07\,deg of the two terms together needs an eccentricity of about one thousandth of the radius of the encoder
\citep{muralikrishnan2015volumetric}, that is, some tens of micrometers.
This is just a hypothesis, although plausible and supported by the data.

\begin{table}[t]
\centering
\caption{Azimuth terms read from the clouds alone, in streets driven in both directions, to be added as
in Eq.~\eqref{eq:azimuth}. The standard error of the fit is given after $\pm$. Note that, according to a more complete model of the cloud, the values of $c$ may be low by 0.002 to 0.013\,deg (see \cref{sect:azimuth.clouds}).
Of these two terms, only the cosine turns the heading.}
\label{tab:clouds}
\scriptsize
\begin{tabular}{@{}lllrrr@{}}
\toprule
Dataset & Recording & Date & Pairs & $c$ (deg) & $s$ (deg) \\
\midrule
KITTI & 02 & 2011-10-03 & 29 & $+0.0323\pm0.0013$ & $+0.057\pm0.003$ \\
KITTI & 16 & 2011-10-03 & 60 & $+0.0306\pm0.0010$ & $+0.056\pm0.001$ \\
KITTI & 08 & 2011-09-30 & 60 & $+0.0373\pm0.0012$ & $+0.040\pm0.002$ \\
\midrule
KITTI-360 & 0004 & 2013-05-28 & 58 & $+0.0392\pm0.0007$ & $+0.030\pm0.001$ \\
KITTI-360 & 0005 & 2013-05-28 & 58 & $+0.0371\pm0.0006$ & $+0.031\pm0.001$ \\
\bottomrule
\end{tabular}
\end{table}

\subsection{The effect on seven odometry methods}
\label{sect:azimuth.runs}

\emph{Setups.} In order to evaluate the effect of the azimuth correction on odometry, we ran seven odometry setups on copies of KITTI's raw recordings. Five of them are LiDAR-inertial:
CIO-LIO \citep{ciolio2026}, DLIO \citep{chen2023dlio}, FAST-LIO2 \citep{xu2022fastlio2}, GLIM \citep{koide2024glim} and
MOLA-LIO-CV \citep{blanco2026molalio}, with the settings of \citet{blanco2026bend}. The other two use no IMU: KISS-ICP
\citep{vizzo2023kissicp} as it comes, and MOLA-LO, the LiDAR-only odometry of the framework of
MOLA-LIO \citep{blanco2025mola}. MOLA-LIO-CV is MOLA-LIO with a constant-velocity predictor in place of its smoother. Note that the MOLA methods are the author's. The two setups without an IMU are relevant because the IMU of KITTI and its ground truth come from the
same device.

\emph{Runs.} The sequences are 00 to 10, without 03, which has no raw recording, and without 08, whose ground truth is the
worst of all (see \cref{sect:reference.rtk}). The elevation has been corrected in every copy, and there are three arms: no azimuth correction, $+c$ and
$-c$, with $s=0$. The azimuth is corrected in the raw points, before any motion compensation. The $c$ of each
sequence comes from the clouds of \emph{other} sequences: 0.0314\,deg on 00 and 01 (mean of 02 and
16), 0.0306 on 02 (from 16) and 0.0373 on the rest (from 08). Hence, no ground truth is involved in its value.
Each run was made three times. The start is changed through the input, in the same way for every method, by correcting the elevation by 0.200, 0.201 and 0.199\,deg.

\emph{Metrics.} The heading drift is the mean, over segments of
\SI{400}{m}, of the vertical component of the relative rotation error against the GPS/INS. The absolute position error (APE) is the root mean square of the position error along the whole path, after a rigid alignment with the ground truth. Note that it is
not the score of the benchmark, which compares segments of up to \SI{800}{m} without aligning the paths (see \cref{sect:sum}).
All the numbers are over the three starts, using the mean for the drift and the geometric mean for the APE. A
sequence counts for a setup if the three arms complete it, that is, with at least 85\% of the path, a path length
within 10\%, and an APE under \SI{60}{m}. The 51 pairs of setup and sequence that did so in the first start did it in the three. CIO-LIO, DLIO and FAST-LIO2 complete five of the nine sequences, since the others start
at speed or have gaps of roughly \SI{1.6}{s} in the IMU stream, where these methods fail with or without the correction. The
predictions were written down before the runs.

\begin{table*}[t]
\centering
\caption{The azimuth correction on KITTI's raw recordings, with the values read from the clouds of
other sequences, for three starts of each run. Heading drift: mean over the sequences (negative: to the right). Gain: change of
the drift per degree of correction, from $+c$ and $-c$. APE ratio: geometric mean of the APE over that as recorded. $^{a}$In brackets, 95\% interval, resampling the sequences. $^{b}$Sequences whose APE falls by
more than 3\%, changes by at most 3\%, or rises by more than 3\% with $+c$. The two setups
below the line use no IMU. See \cref{tab:azimuth_seq} for the results per sequence.}
\label{tab:azimuth}
\scriptsize
\setlength{\tabcolsep}{3pt}
\resizebox{\ifdim\width>\linewidth\linewidth\else\width\fi}{!}{\input{tables/azimuth}}
\end{table*}

\begin{figure*}[t]
\centering
\includegraphics[width=\textwidth]{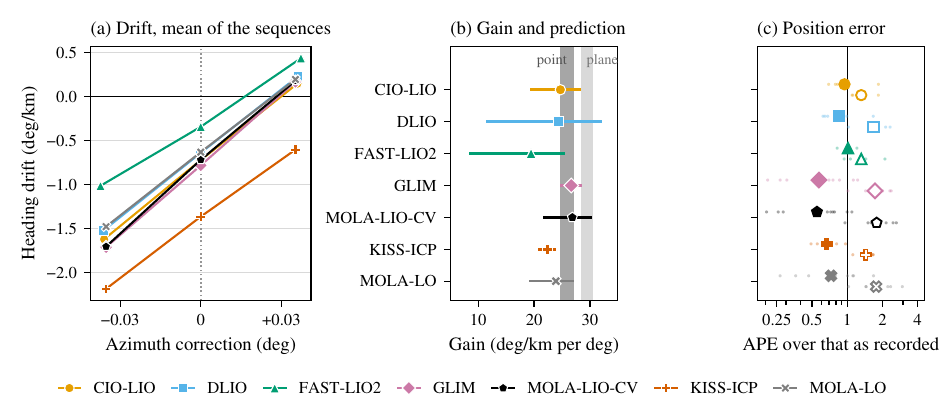}
\caption{Effect of the azimuth correction on seven setups. (a) Heading drift as recorded and with the
corrections $-c$ and $+c$, mean over the sequences of each setup. (b) Gain, with its 95\% interval. The
gray bands are the values predicted from single LiDAR scans, without running any odometry, for point-to-point (dark)
and point-to-plane residuals (light). (c) APE with $+c$ (filled) and $-c$ (hollow) over that as recorded: geometric mean,
and each sequence (dots).}
\label{fig:azimuth}
\end{figure*}

\begin{figure*}[t]
\centering
\includegraphics[width=\textwidth]{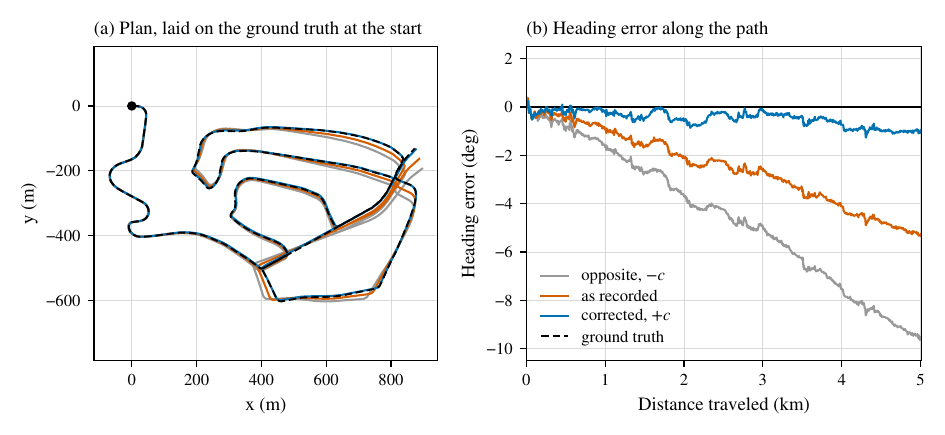}
\caption{Example of the effect of the azimuth correction: KITTI 02 with GLIM, chosen as the longest sequence, with a method that is not the author's (first start).
(a) Trajectories laid on the ground truth by their first \SI{50}{m}. (b) Heading error along the path, which is
$-5.3$\,deg after \SI{5}{km} as recorded, $-1.0$ with the correction and $-9.6$ with the opposite
one.}
\label{fig:azpath}
\end{figure*}

\emph{Heading drift.} As can be seen in \cref{tab:azimuth,fig:azimuth}, without the azimuth correction the setups turn to the right on 47 of the 51 pairs of setup and sequence, by
0.34 to 1.37\,deg/km in the mean. The correction acts on all of
them, with both signs: the drift with $+c$ is to the left of that with $-c$ on 49 of 51 pairs. The two
exceptions are DLIO and FAST-LIO2 on 06, a loop driven twice, whose map holds the heading. The
response is linear, since the mean drift as recorded lies within 0.1\,deg/km of the middle of the other two. With $+c$, the mean
drift falls to between $+0.15$ and $+0.23$\,deg/km in five setups, and to $-0.60$ in KISS-ICP, while
FAST-LIO2, which drifts least as recorded, is over-corrected, to $+0.44$. With $-c$, the drift
is 1.6 to 3.0 times that as recorded. Regarding the pitch drift, it moves by less than 0.1\,deg/km on every pair with $+c$, that is, the two errors act on separate axes. \Cref{fig:azpath} shows one sequence as an example.

\emph{Position error.} The correction of the heading also reduces the position error. Over the 51 pairs, the APE with $+c$ is 30\% lower than that as recorded (geometric mean; 95\% interval over sequences, 13 to 46\% lower). It
falls by more than 3\% on 36 pairs and rises on 11. With $-c$, it is 60\% higher (40 to 81\%), and rises on 46 pairs. Regarding the differences between setups, the three
LiDAR-inertial ones that complete five sequences gain little or nothing (from 15\% lower to 2\% higher), while the
other four gain 27 to 45\%. The correction leads to a larger error on 04, which is only \SI{400}{m} long, on 06, whose map holds the heading, on 09 and, for one setup each, on 01 and 10.

\emph{Differences between starts.} The three starts agree: each of them gives an APE 29 to 30\% lower with $+c$ and 59 to 60\% higher with $-c$, and a drift with $+c$ to the left of that with $-c$ on 49 pairs. The APE of one run changes by 1.6\% between starts (median of the
standard deviations), and by more than 10\% in 7 of the 153 cases. The largest changes are those of CIO-LIO on 05, 18 and 29\%, enough to move the mean ratio of that setup from 0.86 to 1.04, which means that a single sequence of it says little. As for the speed, it plays no role:
on the straight of 01, a highway, at \SI{25}{m/s}, the corrected paths of MOLA-LIO-CV, GLIM and MOLA-LO turn by less than 0.1\,deg/km against
the positions of the GPS/INS, and by about 0.8 without the correction (first start).

\emph{Other possible causes of the drift.} The drift is not an artifact of the attitude of the ground truth. Computed from its positions alone, for the four setups that complete the nine sequences,
the mean drift goes from $-0.71$ to $+0.18$\,deg/km for MOLA-LIO-CV, from $-0.76$ to $+0.20$ for GLIM, from $-1.29$ to $-0.54$
for KISS-ICP, and from $-0.62$ to $+0.21$ for MOLA-LO, as with the attitude. In the other three setups, with five sequences each, the level from the positions is uncertain ($-1.75$ to $-0.03$ as recorded), although the correction moves it to the same side, by
0.5 to 0.9.
The rotation of the car during the scan, another known cause of heading error on KITTI, which acts in the
turns, does not explain the drift either: our runs undo it, the drift is there on straight roads, and over windows of \SI{400}{m} it does not grow with how much
the car turns.

\emph{Correction that stops the drift.} As can be seen in \cref{fig:azvalues}, the drift becomes zero with a correction between 0.027 and 0.030\,deg in five setups,
below the 0.035 of the clouds (this difference is discussed in \cref{sect:discussion}), while it takes 0.016 in FAST-LIO2 and 0.062 in
KISS-ICP. No setup is compatible with zero, and all of them have the sign of the clouds. The excess of KISS-ICP has a cause of its own. This method keeps the first point that falls in each voxel, and the points come
in the order of the scan, hence it always keeps the same side of the voxel. On the scans of the benchmark (01,
05, 09 and 10), reversing the order of the points changes its drift by 0.6\,deg/km, from $-0.60$ to
$-1.19$. The middle of the two orders is $-0.89$, near the other setups, and it becomes $-0.03$ with the azimuth
correction. Therefore, a drift as recorded mixes the error of the sensor with the particularities of the method, whereas the
response to the correction, being a difference, does not.

\emph{Values of the more complete model.} Since the more complete model of \cref{sect:azimuth.clouds} asks for a larger correction, we want to know whether it suits the odometry better. Hence, we have repeated the first start of the 51 pairs with its values, taken from
other sequences as above, and with the criterion to decide written down before the runs. Two options have been evaluated: (i) only the new $c$, of 0.0395 to 0.0434\,deg, and (ii) the whole calibration, that is, both terms with one and with three periods per turn, and the range and azimuth of each laser.
In comparison to the values of \cref{tab:clouds}, the APE is 5\% higher with the first option (geometric mean; 95\% interval over sequences, from 5\% lower to 16\% higher), and 4\% lower with the second one (from 11\% lower to 2\% higher). The translation error, computed as in \cref{sect:sum} for the four setups that complete the nine
sequences, is 0.007 points higher with the first option (0.0005 to 0.024), and 0.003 points higher with the second one (from 0.003 lower to 0.010 higher). Therefore, neither option clearly improves the odometry, and the values of \cref{tab:clouds} have been kept. Note that this does not imply that the more complete model is wrong, since each odometry also has small errors of its own.

\emph{Other errors of the sensor.} We also looked for any other steady error left to correct. On the scans of the benchmark, with both angles corrected, we measured how MOLA-LO responds to six more errors of the sensor: elevation and range of all the beams, the upper block of lasers against
the lower one in elevation and in azimuth, and the two terms with two periods per turn. Then, we took for each sequence the correction that best suits the other nine. None of these corrections lowers the error of the sequence left out, and those that the ground truth asks for are below 0.002\,deg of
elevation and \SI{4}{mm} of range.

\subsection{The gain agrees with the law}
\label{sect:azimuth.gain}

Proposition~1 predicts the gain from the geometry of the LiDAR scans alone. In order to compare this prediction with the measured gains, we took six scans of each of
the nine sequences, thinned to one point per voxel of 0.5 or \SI{1}{m}, with ranges of 3 to
\SI{100}{m}, and solved for the rigid motion that best absorbs the change of the distortion after a
step ahead, over the real points and local planes of each scan. This computation runs no odometry and has no parameter fitted to the
drift, although it was done after the runs. For the cosine term, it gives 24.6 to 27.2\,deg/km per degree with point-to-point residuals ($1000/\bar
r$ is 24.4 to 26.9), and 28.3 to 30.5 with point-to-plane ones. The measured gains are
22.4 to 26.9 in six setups and 19.4 in FAST-LIO2, whose interval reaches 25.3 (see \cref{fig:azimuth}b). These values are near the prediction, and mostly a little
below it. KISS-ICP, the setup with point-to-point residuals, measures 22.4.

The other harmonics behave as stated by the proposition. On the same scans, a constant azimuth offset
gives exactly zero, the sine term about 0.5\,deg/km per degree or less, and the twice-per-turn terms at
most 2.8 in the mean of the scans, although up to about 10 on single sequences, whose points are not spread evenly. This explains
why the sine term of KITTI's LiDAR, larger than the cosine in 2011, goes unnoticed. The cosine term with three periods per turn is an exception, since the points of a street are not spread evenly: it gives 12.9 to 17.4\,deg/km per degree in the mean of the scans, about half the gain of the first one. Given its size in this LiDAR, it has the same effect as lowering $c$ by approximately 0.002\,deg. Regarding the uniform
elevation error, the same computation gives 24 to 38\,deg/km per degree, while the gains measured
on KITTI, against gravity, are 25 to 44 \citep{blanco2026bend}.

\subsection{Same LiDAR and same error in KITTI-360}
\label{sect:azimuth.kitti360}

KITTI-360 \citep{liao2023kitti360} was recorded in 2013, also with an HDL-64E. The authors of CT-ICP note that the acquisition
setup was the same as KITTI's, and apply the same elevation correction to both \citep{dellenbach2022ct}. We can show that the LiDAR is indeed the same unit. The driver
turns the ranges into points by means of the maker's table of the unit, with an elevation and an offset for each of the 64 lasers, and
that table can be read back from the raw points. The points of KITTI-360 (drives 0003 and 0007) lie on
the table of KITTI within 0.00001\,deg in the median and 0.0003\,deg at the 99th percentile. A reused table would lead to the same result. However, the
errors that remain in each laser match too: read from the clouds of the two datasets, the residual
range errors of the lasers on drive 0004 correlate with those on 08 and 16 at 0.71 and 0.59 (with the lasers shuffled, under 0.4), and
their azimuth offsets at 0.62 and 0.56 (under 0.51).

Therefore, the two datasets are two measurements of one sensor, twenty months apart. From the clouds alone,
drives 0004 and 0005 of KITTI-360 give $c=+0.039$ and $+0.037$\,deg (see \cref{tab:clouds}), inside the uncertainty of
the values of 2011, and the value of 0005 was predicted before its fit ($+0.039\pm0.006$). The term that turns the heading is stable, as would be expected from a mechanical cause, whereas the sine term is lower in
2013 (0.030 against 0.040 to 0.057), for a reason that we do not know. The
odometry agrees with these values. MOLA-LO, run on three drives with three corrections and three starts of each, stops drifting at $+0.017$ to $+0.032$\,deg on 0007,
$+0.026$ to $+0.039$ on 0003 and $+0.027$ to $+0.037$ on 0004. The opposite correction raises its translation error on
the three drives, by 12 to 36\%, while the right one lowers it on the three, by 2 to 19\% (see \cref{sect:appendix.kitti360}, which also describes what has changed since the first version of this article).

%% file: tables/azimuth.tex
\begin{tabular}{@{}lrrrrrrrrr@{}}
\toprule
 & & \multicolumn{3}{c}{Heading drift (deg/km)} & Gain & Zero-drift & \multicolumn{2}{c}{APE ratio} & APE$^{b}$ \\
\cmidrule(lr){3-5}\cmidrule(lr){8-9}
Method & Seq. & recorded & $+c$ & $-c$ & (deg/km)/deg$^{a}$ & correction (deg)$^{a}$ & $+c$ & $-c$ & $-$/$=$/$+$ \\
\midrule
CIO-LIO & 5 & $-0.72$ & $+0.15$ & $-1.62$ & 24.7 {\scriptsize [19.5, 28.2]} & $+0.030$ {\scriptsize [+0.009, +0.049]} & 0.95 & 1.32 & 4/0/1 \\
DLIO & 5 & $-0.64$ & $+0.23$ & $-1.52$ & 24.3 {\scriptsize [11.6, 32.0]} & $+0.027$ {\scriptsize [+0.014, +0.034]} & 0.85 & 1.67 & 3/1/1 \\
FAST-LIO2 & 5 & $-0.34$ & $+0.44$ & $-1.01$ & 19.4 {\scriptsize [8.5, 25.3]} & $+0.016$ {\scriptsize [+0.006, +0.025]} & 1.02 & 1.32 & 1/1/3 \\
GLIM & 9 & $-0.78$ & $+0.17$ & $-1.71$ & 26.7 {\scriptsize [24.8, 28.4]} & $+0.029$ {\scriptsize [+0.022, +0.035]} & 0.57 & 1.73 & 7/0/2 \\
MOLA-LIO-CV & 9 & $-0.72$ & $+0.18$ & $-1.71$ & 26.9 {\scriptsize [21.8, 30.1]} & $+0.028$ {\scriptsize [+0.021, +0.034]} & 0.55 & 1.78 & 7/1/1 \\
\midrule
KISS-ICP & 9 & $-1.37$ & $-0.60$ & $-2.19$ & 22.4 {\scriptsize [20.9, 23.7]} & $+0.062$ {\scriptsize [+0.054, +0.070]} & 0.67 & 1.44 & 9/0/0 \\
MOLA-LO & 9 & $-0.63$ & $+0.19$ & $-1.48$ & 23.9 {\scriptsize [19.3, 26.9]} & $+0.027$ {\scriptsize [+0.022, +0.032]} & 0.73 & 1.77 & 5/1/3 \\
\midrule
All & 51 & & & & & & 0.70 & 1.60 & 36/4/11 \\
\bottomrule
\end{tabular}

%% file: sections/reference.tex
\section{Errors of the ground truth and of the published scans}
\label{sect:reference}

This section addresses four errors of the ground truth, and then one of the published LiDAR scans. The ground truth of the benchmark is the output of a GPS/INS, an OXTS RT3003 at \SI{100}{Hz}, taken to the frame of the left camera
through the published calibrations \citep{geiger2012kitti,geiger2013vision}. The raw recordings contain the output of the unit itself for ten of
the eleven training sequences (all but 03), including its velocity, its mode and its own estimate of the error. They have been used to check the ground
truth without any odometry, where that is possible.

\subsection{The yaw of the calibration}
\label{sect:reference.yaw}

On a straight, a car travels along its own axis, hence the direction of travel reveals the yaw of each sensor. In the frame of the LiDAR, the odometry travels at $+0.25\pm0.02$\,deg
from the forward axis, on 00 and on 04, recorded on two days. The left camera, whose motion comes from the images alone and is taken to the
frame of the LiDAR with the camera calibration of the day, gives $+0.24\pm0.03$ on 00 and $+0.18$ to $+0.22$ on 04. In contrast, the GPS/INS, taken to the same frame with the published calibration,
gives $-0.03\pm0.07$ and $0.00\pm0.04$, while in its own frame it is aligned with the car within 0.05\,deg. As can be seen, the value that does not agree with the others is
the published rotation between the GPS/INS and the LiDAR. It is one file, the same for the five days of recording, and its yaw is off by approximately 0.3\,deg.

The authors of the dataset obtained this rotation by hand-eye calibration on one drive \citep{geiger2013vision}. However, a car turns almost only about the vertical, and such rotations do not show the
yaw between the two sensors, which then rests on the translations alone. A yaw of this size has also been noted by public software projects, with other explanations
\citep{calibrex2026kitti}.
Since the benchmark compares relative motions without aligning the trajectories, a constant yaw of 0.3\,deg costs up to 0.5\% of
translation error on a straight, which is as large as the error of the best methods.

\emph{A correction that is already in use.} Interestingly, a good part of this yaw is already in a correction published by the authors of SOFT2 \citep{cvisic2023soft2}, the method that leads the public table. They recalibrated the cameras of KITTI \citep{cvisic2021recalibrating}, and the file that goes with that work \citep{kittical2021} includes a
rotation to be applied to the trajectories before evaluating them, since the axes of their camera differ from those of the benchmark. For the sequences 00 to 02, its Euler angles are exactly 0.4, 0.4 and $-0.1$\,deg, and 0.3, 0.1 and $-0.1$\,deg for 04 to 12. We have also computed this rotation from the two calibrations alone, as the one that best aligns the
rays of the same pixels. The difference between both has a yaw of 0.22\,deg for 00 to 02, which changes by less than 0.01\,deg between regions of the image, while it is under 0.1\,deg for 04 to 12. The former has the direction of the error described above, and most of its size. In order to evaluate its effect, we applied only this yaw of 0.22\,deg to the
trajectories of the four LiDAR odometries of \cref{sect:sum}, which do not use those cameras: on 00 to 02, their translation error is 6 to 23\% lower. Therefore, part of the gain that has been reported with that calibration may come from a better agreement with the ground truth, and not from a better odometry. Note that this is not a fault of that method, whose
rotation is public, and that our own entry also corrects this yaw. However, such a correction should be reported apart.

\subsection{The map projection}
\label{sect:reference.projection}

The development kits of KITTI and KITTI-360, and the common reader \texttt{pykitti}, convert latitude $\varphi$ and longitude $\lambda$ into meters by means of a Mercator projection of the \emph{sphere}
of radius $a=\SI{6378137}{m}$, scaled by the cosine of the latitude $\varphi_0$ of the first position (of a fixed origin, in KITTI-360):
\begin{equation}
x = a\cos\varphi_0\,\lambda ,\qquad y = a\cos\varphi_0\,\ln\tan\Big(\frac{\pi}{4}+\frac{\varphi}{2}\Big) .
\end{equation}
However, GPS coordinates are those of the WGS84 \emph{ellipsoid}, where a small step measures $N\cos\varphi\,d\lambda$ to the east and $M\,d\varphi$ to the north, with the radii of curvature
$N=a/(1-e^2\sin^2\varphi)^{1/2}$ and $M=a(1-e^2)/(1-e^2\sin^2\varphi)^{3/2}$, and $e^2=0.00669$. Near $\varphi_0$, the projection gives $a\cos\varphi\,d\lambda$ and $a\,d\varphi$ instead. The ratio of the true distance to that of the
ground truth is thus
\begin{equation}
N/a = 1.0019 \ \text{(east-west)},\qquad M/a = 0.9990 \ \text{(north-south)}
\end{equation}
at the 49\,deg of latitude of Karlsruhe. That is, the ground truth is short by 0.19\% in one direction and long by 0.10\% in the other. Note that this
follows from geometry, with nothing fitted.

\begin{figure}[t]
\centering
\includegraphics{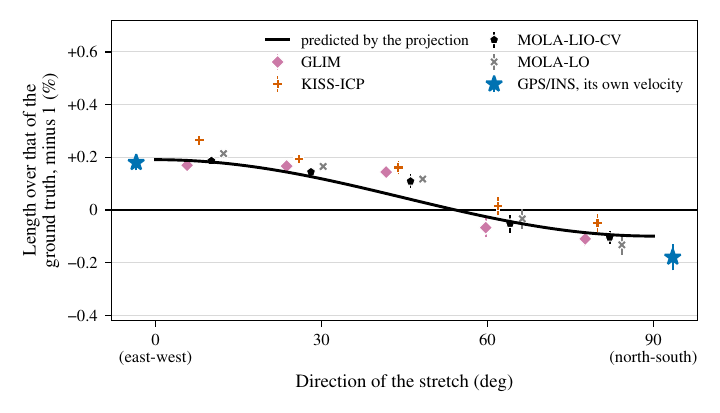}
\caption{The ground truth of KITTI stretches distances depending on the direction. The curve is the prediction from the projection, with nothing fitted. Markers are the length of straight stretches of \SI{100}{m} of four odometries, with the
azimuth corrected, over that of the ground truth (median of each bin and its standard error; nine sequences). Stars represent the GPS/INS alone, that is, its velocity integrated over stretches of
\SI{5}{s} against its own projected positions, east-west and north-south.}
\label{fig:projection}
\end{figure}

\emph{The published poses} have this error. On 331 straight stretches of \SI{100}{m} of nine training sequences, we compared the distance between the poses that the benchmark publishes with the exact distance on the
ellipsoid between the coordinates of the GPS/INS at the same times. The published distances are $-0.192$\% off from east to west and $+0.109$\% from north to south. With respect to the formula of the sphere, they are off by $-0.004$ and $+0.008$\%.

\emph{Two other sources}, which do not use the coordinates, agree with this result (see \cref{fig:projection}). The first one is the velocity that the GPS/INS also reports, in meters per second to the east and to the north.
Integrated over 200 stretches of \SI{5}{s} without gaps and with a reported accuracy better than \SI{0.15}{m}, that velocity gives distances
$+0.18\pm0.03$\% longer than the projected positions to the east, and $-0.18\pm0.05$\% to the north. This is a difference of $0.36\pm0.06$\%, where the projection predicts 0.29. The second one is the odometry:
on straight stretches of \SI{100}{m}, four methods measure a difference of 0.33 to 0.37\%, $\pm0.04$ to 0.05.

Due to this projection alone, a perfect odometry would get a translation error of 0.10\%. Undoing it lowers the translation error of the four methods by 0.019 to 0.031 points, on 35 of the 36 pairs of method and
sequence. The test sequences presumably went through the same conversion, in which case the table of the benchmark would have the same error for every method. Note that an odometry cannot correct for this error, because it does not know where north is, while the ground truth can be corrected.

\subsection{Stretches without RTK}
\label{sect:reference.rtk}

\begin{figure*}[t]
\centering
\includegraphics[width=\textwidth]{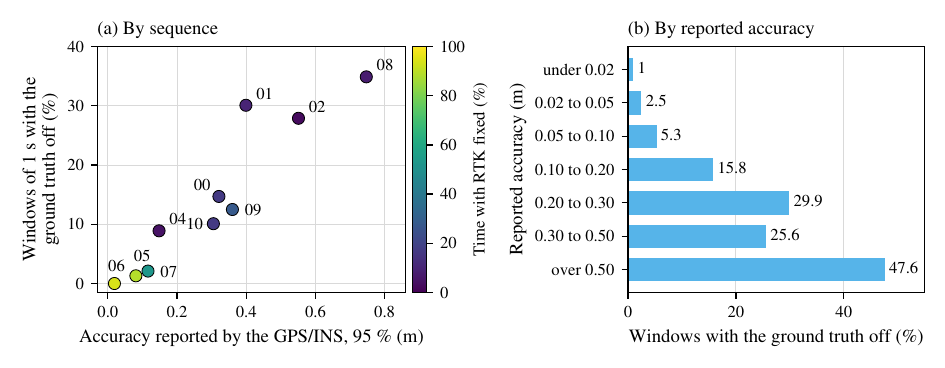}
\caption{The ground truth is off where the GPS/INS reports a poor accuracy. (a) Share of the windows of \SI{1}{s} in which the ground truth departs by more than \SI{0.15}{m} from four odometries, against the
95th percentile of the position accuracy that the GPS/INS reports, for the ten training sequences with raw data. (b) The same share by the reported accuracy, for all the sequences but 08.}
\label{fig:reference}
\end{figure*}

Sequence 08 is well known for its poor ground truth. In order to find out whether other sequences are affected as well, we compared the displacement over \SI{1}{s} of the ground truth of every training sequence with the median of four LiDAR odometries, SiMpLE \citep{bhandari2024simple}
and three runs of the MOLA family, after removing the yaw of \cref{sect:reference.yaw}. In the following, a window is said to be \emph{off} if they differ by more than \SI{0.15}{m}. Using SiMpLE alone gives
the same shares within one point. As can be seen in \cref{fig:reference}a, the fault of 08 is in most sequences, in different amounts: 35\% of the windows of 08, 30\% of 01, 28\% of 02, 15\% of 00, and
2\% or less of 05, 06 and 07. The worst jumps are of 1 to \SI{2}{m} within a second. The error belongs to the ground truth and not to the LiDAR, since on 00 a stereo odometry that never reads the scans is closer to the
LiDAR than to the ground truth in 99\% of the 678 windows.

The GPS/INS itself warns about this problem, since it reports with each sample the accuracy of its own position. Between sequences, the share of windows off follows that reported accuracy (rank correlation $+0.98$ with its 95th percentile) and the time without an RTK
fix ($-0.72$ with the time in that mode). Within them, the share goes from 1\% where the reported accuracy is under \SI{0.02}{m} to 48\% where it is over \SI{0.5}{m} (see \cref{fig:reference}b), and from 4\% with RTK fixed to
26\% in differential mode. Neither the number of satellites, nor the buildings or woods of the map, nor what the LiDAR sees around the car are related to it in a significant way. For example, highway 01 has an open sky and
RTK fixed 10\% of the time, whereas the streets of 05 have it 89\%. Therefore, the likely cause is the lack of correction signals and not blocked satellites, although the public data
cannot settle this question. What they do give is a filter that uses no odometry, namely the reported accuracy. In what follows, a segment has \emph{good GPS} if that accuracy is better than \SI{0.10}{m} all along it.

\subsection{Outages of the GPS/INS}
\label{sect:reference.outages}

The authors of KITTI report short losses of the link with the GPS/INS, which the synchronized raw data fill by linear interpolation, with a mark on each sample \citep{geiger2013vision}. However, the pose files of the odometry benchmark carry no mark, and we have not found
any work that measures these outages in it. They can be detected from the time stamps of the unit. In the nine training sequences with raw data, all but 03 and 08, its record of \SI{100}{Hz} stops 14 times, for 1.5 to \SI{1.9}{s}: nine times on 00, three on 02, and once on 05 and on 06. No other gap is longer than \SI{0.08}{s}.

\begin{figure}[t]
\centering
\includegraphics{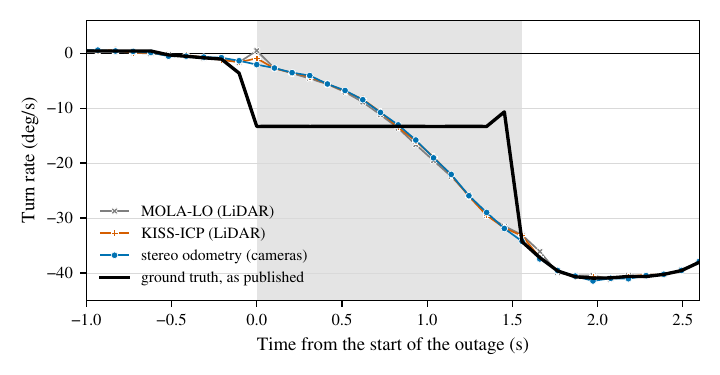}
\caption{Example of an outage of the GPS/INS: frames 2965 to 2980 of sequence 00 (shaded). Two LiDAR odometries and a stereo odometry agree on how the car enters the curve, while the published ground truth turns at a constant rate.}
\label{fig:outage}
\end{figure}

The published poses of the 214 frames inside (1.2\%) are a straight interpolation between the two ends. From one frame to the next, their turn and their advance change by 0.0003\,deg and \SI{0.8}{mm} in the median, that is, a hundredth and a tenth of what they change in the frames around. A car does not
move like that. In the example of \cref{fig:outage}, it enters a curve, and two LiDAR odometries and a stereo odometry that never reads the scans agree on how it turns, while the heading of the ground truth departs from them by about 6.5\,deg, and comes back at the end of the outage.

Next, we evaluate the impact of these outages on the score. The benchmark lays each segment on the pose of the ground truth at its start, hence a wrong heading there turns the whole segment. Of the 11\,754 segments of the ten training sequences other than 08, 306 (2.6\%) start or end in an outage. Note that the segments of 03 are included in the total, although its outages, if any, are unknown, since it has no raw recording. Three unrelated methods have been scored, each with the yaw
of \cref{sect:reference.yaw} taken from the other sequences: our entry of \cref{sect:sum}, KISS-ICP, and the trajectories that the authors of SiMpLE publish \citep{bhandari2024simple}. In the three cases, the segments that start in an outage have an error of 1.5\%, three to four times that of the rest, while those that only end in one are like the rest. Without the 306 segments, the error falls by 0.017 to
0.018 points in the three (from 0.391 to 0.373\% in our entry). For comparison, the first four methods of the table are as close as that (0.53 to 0.55\%).

Note that the filter by the reported accuracy does not detect an outage, because the unit reports nothing during it, and in five of the 14 it had RTK fixed just before. Of the segments with good GPS, 2.2\% touch one. Without them, the error of our entry on that subset falls from 0.208 to 0.190\%. Moreover, where the reported accuracy is under \SI{0.02}{m}, \emph{all} the windows off of
\cref{fig:reference}b are in an outage or within a second of one. The remedy is a list of frames, which is provided as the ancillary file \texttt{outages.csv}, and the segments that start or end in them have to be left out. The test sequences presumably have outages too, which cannot be located without their raw data.

\subsection{The motion compensation of the published scans}
\label{sect:reference.deskew}

The LiDAR scans of the benchmark are published already compensated for the motion of the car during each scan. A scan takes
\SI{103.7}{ms}, while the GPS/INS gives a sample every \SI{10}{ms}. In order to check this compensation, we compared 750 raw scans of 01, compensated by us, with the published ones, point by point. We found that the published
compensation took away the motion of ten or of eleven samples and nothing in between: 3.6\% too little on 63\% of the scans, and 6.0\% too much on
the rest. At \SI{25}{m/s}, this leaves the points at the end of the scan 9\,cm short or 15\,cm long. Since the error is zero in the mean ($-0.1\pm0.2$\%), it neither bends nor turns the
trajectory. However, it adds noise: without it, the scatter of the odometry from scan to scan falls from 12.6 to \SI{6.3}{mm} along the road and from 0.020 to 0.007\,deg in yaw, while the translation error of 01 stays the same (0.568 and
0.566\%). Hence, this error is relevant for studies on the noise of a method, or on its behavior at high speed, for which it is better to use the raw scans, since they do not have it.

%% file: sections/sum.tex
\section{What the errors add up to}
\label{sect:sum}

\begin{figure*}[t]
\centering
\includegraphics[width=\textwidth]{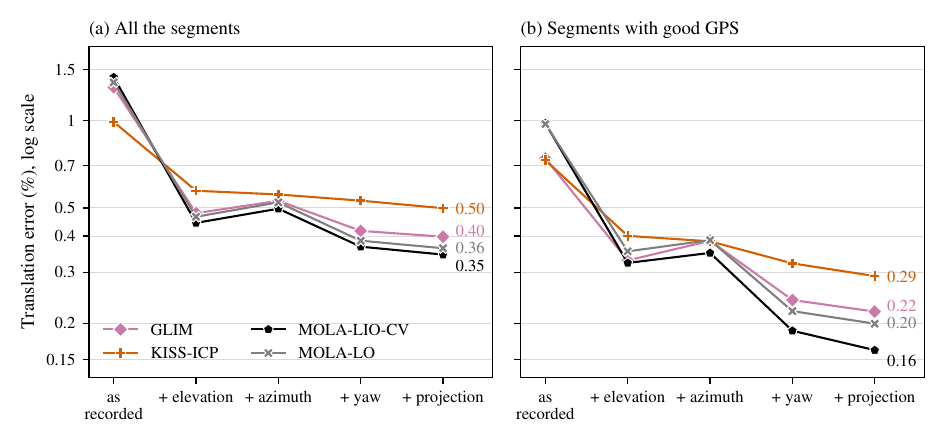}
\caption{Translation error of the KITTI odometry benchmark as its systematic errors are removed one by one, for the four setups that complete the nine raw sequences: the recordings as they are; with the elevation corrected, as is usual; with
the azimuth corrected too; with a constant yaw taken from the ground truth of the other sequences; and with the map projection of the ground truth undone. (a) All the segments. (b) Only the segments with good GPS,
a quarter of them, that is, those along which the GPS/INS reports an accuracy better than \SI{0.10}{m}. The scale is logarithmic.}
\label{fig:ladder}
\end{figure*}

In this section, we quantify the joint effect of the errors on the score of the benchmark. To that end, they have been removed one by one, on the raw recordings, for the four setups that complete the nine sequences, over the three starts. The results are shown in \cref{fig:ladder}. The reported number is that of the benchmark: the mean, over segments of 100 to \SI{800}{m}, of the
translation error in percent. The ground truth, at \SI{100}{Hz}, is interpolated at the time of each pose, and the poses inside the outages of \cref{sect:reference.outages} have been left out.

\emph{Elevation.} With the recordings as they are, the four setups have an error of 0.99 to 1.41\%. Correcting the elevation, as is usual, lowers it by 42 to 69\%, more than any of the corrections that
follow. Although the latter are smaller, together
they remove 0.07 to 0.10 points more, and many methods are closer than that in the table of the benchmark.

\emph{Azimuth alone.} Correcting the azimuth alone makes the score worse in three of the four setups, by 0.05 to 0.06 points, although it lowers their position error by 27 to 45\%.
This happens because the drift to the right was compensating for part of the yaw of the calibration. Therefore, whoever tries the azimuth correction and looks only at that score will discard it.

\emph{All the corrections.} Together, the corrections are a good part of the score. With the azimuth, the yaw and the projection corrected as well, the error of the four setups falls from 0.44--0.57\% to 0.35--0.50\%. On the segments
with good GPS, it falls from 0.32--0.40 to 0.16--0.29\%, by 27 to 50\%. Note that the yaw is the only number here that comes from the ground truth. It is one constant, taken for each sequence from
the others, and it has to be declared by whoever uses it. The azimuth comes from the clouds of other sequences, and the projection from geometry.

\emph{Heading of the ground truth.} Part of what is left comes from the heading of the ground truth. The benchmark compares each segment from the attitude of the ground truth at its start. A heading error of 0.1\,deg there, the resolution that its authors give for
the unit \citep{geiger2013vision}, moves the end of the segment sideways by 0.17\% of its length. In order to evaluate this effect, we replaced that heading by the one that lays the \SI{100}{m} of the run \emph{before} the start on the positions of the ground truth, such that
nothing of the segment itself is used. On the segments with good GPS, before their start too, the error falls further, from 0.15--0.20 to 0.12--0.17\% in GLIM, MOLA-LIO-CV and MOLA-LO, while in KISS-ICP, whose own error is larger, it stays at 0.29. As a placebo, we also used the heading correction of another place, with which the error rises in the four. The heading found in this way scatters by 0.11 to 0.12\,deg around its mean (robust standard deviation). Since it is noise and not a systematic error, it
does not favor any method, but it sets a floor: no odometry can score below it.

\emph{How to evaluate on KITTI.} From these results, our recommendations are:
\begin{itemize}
\item Correct the azimuth of the scans together with their elevation: $\alpha+c\cos\alpha$, with $c=+0.033$\,deg, before any motion compensation. On the scans of the benchmark, which are already compensated, correcting afterwards differs by
\SI{0.4}{mm} RMS at most.
\item Never judge a correction, nor tune a method, by the translation error alone. The heading drift per kilometer and the position error after an alignment are not affected by the yaw of the calibration.
\item Undo the projection of the ground truth, by multiplying its eastings by 1.0019 and its northings by 0.9990, before taking it to the frame of the sensor. On the training sequences this needs the heading of the first pose, which the
raw recordings give.
\item Leave 08 out, as well as the segments that start or end in an outage of the GPS/INS (see \cref{sect:reference.outages}), and report those with good GPS apart from the rest.
\item Read differences of a few hundredths of a percent between methods in the light of \cref{fig:ladder}, since they are smaller than the errors of the data.
\end{itemize}
None of this can be applied to the ground truth of the test sequences, which is not public. However, a submission can correct the azimuth, which is a calibration of the sensor from its own clouds, and the yaw, if it says where it comes from. We did both, and said so,
in our entry MOLA-LO 2026: with the same code, two submissions of the same day had 0.59\% without the two corrections and 0.55\% with them. (The entry was updated two days later with the sine term and
a change in the local map of the method. The table still shows 0.55\%, and that update is not evidence for the corrections.)

%% file: sections/discussion.tex
\section{Discussion}
\label{sect:discussion}

\emph{Two angles.} An elevation error does not show in loop closures, while it does against gravity. In contrast, an azimuth
error does not show against gravity, while it does where a street is driven back. Note that fusing an IMU does not remove either of them, since the LiDAR-inertial
setups turn like those without one. A loop closure does not solve the azimuth error either: it corrects the heading at
the revisit, and the path between revisits stays curved. Both errors are too small to be noticed
in a single cloud, but they matter because every registration adds them with the same sign.

\emph{Limits.} The azimuth error has been shown on one LiDAR, and whether others have it is left open. Its cause, an encoder off its axis, is inferred, since nobody has put this
LiDAR on a turntable. The heading of a trajectory wanders by roughly 1\,deg/km between
stretches of \SI{400}{m}, for a reason that we do not know. Therefore, \emph{a single short sequence cannot measure this
error}: it takes several kilometers, or streets driven in both directions. Moreover, the correction read from the clouds is larger than the one
that stops the drift in five of the setups, always to the same side: by approximately 0.007\,deg with the values of \cref{tab:clouds}, and by about 0.010\,deg with the more complete model, once the effect of its third harmonic is discounted.
We have no explanation for this difference. It is also worth mentioning that the seven setups are not seven independent measurements: two of them share their framework,
and all of them share the sequences and the ground truth. The IMU of the recordings is that of the GPS/INS, and only the two setups without an IMU are free of it. Regarding the ground truth, the lack of correction signals is the likely cause
of its jumps, not a proven one, and the test sequences are assumed, not known, to have the same projection and calibration.

\emph{Beyond KITTI.} The law of \cref{sect:law} holds for any spinning LiDAR, and two of its consequences are practical. First, a dataset that drives a street in both directions can check the azimuth of its LiDAR without
a turntable. Secondly, if the yaw of a LiDAR odometry always drifts to the same side, it should not be tuned away before that check. As for the map projection, it concerns every dataset that took its conversion from KITTI's development kit, at any latitude:
the difference between the two directions is largest at the equator, 0.67\%, and vanishes only at the poles.

\subsection*{Use of generative AI}
This work used Claude Code, an agentic coding tool by Anthropic, with the models Claude Opus 5.6 and Claude Fable 5.2, under the author's direction. It was used to write and run the scripts of the experiments and to analyze the data and create figures and table scripts and to draft the text.
It was also used to derive the propositions of \cref{sect:law}, to find the map projection error, and to search the literature.
The author reviewed and verified all content, analyses and references, and takes full responsibility for them.

\section{Conclusion}
\label{sect:conclusion}

This article has shown that the data of the KITTI odometry benchmark have, apart from the known error of elevation, (i) an azimuth error of the LiDAR of about 0.035\,deg with one period per turn, (ii) a yaw error of 0.3\,deg in the calibration of the ground truth, (iii) a map projection that
stretches distances depending on the direction, (iv) stretches without RTK, (v) outages of the GPS/INS filled by interpolation, and (vi) a motion compensation in whole samples. Each of them is comparable to the differences between the methods at the top of the table. The azimuth error turns every setup that we
ran, by the amount that the geometry predicts: the angular error for every mean range traveled. With the first three corrected, and where the ground truth is good, the translation error of the four setups that complete the sequences is 27 to 50\% lower than it seems.
Hence, part of the error that has been attributed to odometry methods on KITTI for fifteen years may be in the data.

\section*{Data availability statement}

The recordings analyzed are public. The per-run results behind the tables and figures, and the script of the predicted gains, are ancillary files of the arXiv version of this article. The tool that writes corrected copies of
recordings is available at \url{https://github.com/MOLAorg/lidar_bag_correction} \citep{lidarbagcorrection}.

\section*{Conflict of interest statement}

The author develops MOLA-LIO, evaluated here in the variants MOLA-LIO-CV and MOLA-LO, and the open-source tool that writes the corrected recordings, and declares no other conflict of interest.

%% file: sections/appendix.tex
\section{The raw recordings}
\label{sect:appendix.raw}

The runs use KITTI's unsynchronized raw recordings, which have been converted into one recording per sequence as described by \citet{blanco2026bend}. Each
LiDAR scan starts at the rear of the car and turns clockwise seen from above, and the time of each point follows from its azimuth. The IMU stream is that of the GPS/INS at \SI{100}{Hz}, and the ground truth is the pose of the GPS/INS
in the frame of the LiDAR, within \SI{1}{cm} RMS of the poses of the benchmark. Note that the poses of the benchmark carry the projection of \cref{sect:reference.projection}.

MOLA-LO compensates these scans at the filtered speed of its motion model, which lags when the car brakes or speeds up (see \cref{sect:appendix.kitti360}). If the speed of the last step is used instead, in one start of the runs with both angles corrected, its error on the nine sequences goes from 0.363 to 0.358\% (95\% interval of the
change, $-0.017$ to $+0.006$ points), and on the segments with good GPS from 0.197 to 0.169\% ($-0.054$ to $-0.008$). \Cref{fig:ladder} keeps the former, hence it may overstate what is left of the error of MOLA-LO where the GPS is good. The setups with an IMU do not use that speed.

\section{Proof of Proposition 1}
\label{sect:appendix.proof}

\emph{Azimuth.} The error displaces a point $\mathbf{p}=(x,y)=\rho(\cos\alpha,\sin\alpha)$ by
$\mathbf{d}(\mathbf{p})=\varepsilon(\alpha)\,\mathbf{J}\mathbf{p}$, to first order. After a step $\Delta s$ of the
sensor along $x$, the same scene point is at $\mathbf{p}-(\Delta s,0)$, hence the new LiDAR scan differs from the map by
$-\Delta s\,\partial_x\mathbf{d}$. The registration moves the new scan by a small rotation $\Delta\psi$ and a
translation $\mathbf{t}$ that minimize
\begin{equation}
\sum\big\lVert \Delta\psi\,\mathbf{J}\mathbf{p}+\mathbf{t}-\Delta s\,\partial_x\mathbf{d}\big\rVert^2 .
\end{equation}
Since $\sum\mathbf{J}\mathbf{p}=\mathbf{0}$, the rotation decouples from the translation, and since
$\lVert\mathbf{J}\mathbf{p}\rVert^2=\rho^2$,
\begin{equation}
\Delta\psi\,\sum\rho^2=\Delta s\,\sum(\mathbf{J}\mathbf{p})\cdot\partial_x\mathbf{d} .
\label{eq:moment}
\end{equation}
With $\partial_x\alpha=-\sin\alpha/\rho$ and $\partial_x(\mathbf{J}\mathbf{p})=\mathbf{J}\hat{\mathbf{x}}$,
\begin{equation}
(\mathbf{J}\mathbf{p})\cdot\partial_x\mathbf{d}
=\varepsilon\,(\mathbf{J}\mathbf{p})\cdot(\mathbf{J}\hat{\mathbf{x}})-\varepsilon'\,\frac{\sin\alpha}{\rho}\,\rho^2
=\rho\,(\varepsilon\cos\alpha-\varepsilon'\sin\alpha) .
\end{equation}
For $\varepsilon=\varepsilon_c\cos\alpha$ this is
$\rho\,\varepsilon_c(\cos^2\alpha+\sin^2\alpha)=\rho\,\varepsilon_c$, thus
$\Delta\psi=\varepsilon_c\,\Delta s\,\sum\rho/\sum\rho^2=\varepsilon_c\,\Delta s/\bar r$: (i). For
$\varepsilon=\varepsilon_s\sin\alpha$ it is
$\rho\,\varepsilon_s(\sin\alpha\cos\alpha-\cos\alpha\sin\alpha)=0$, and for a constant $\varepsilon_0$ the sum is
$\varepsilon_0\sum\rho\cos\alpha=\varepsilon_0\sum x=0$. A shift of the beams by a fixed distance $b$ is
$\mathbf{d}=(b/\rho)\,\mathbf{J}\mathbf{p}$, for which $(\mathbf{J}\mathbf{p})\cdot\partial_x\mathbf{d}=b\cos\alpha-b\cos\alpha=0$ at every
point: (ii). If range and azimuth are independent and the azimuth
is uniform, the sum in \eqref{eq:moment} is $N\langle\rho\rangle$ times the mean over a turn of
$\varepsilon\cos\alpha-\varepsilon'\sin\alpha$; integrating the second term by parts, that mean is
$\frac{1}{2\pi}\int_0^{2\pi}2\,\varepsilon\cos\alpha\,d\alpha=\varepsilon_1$: (iii).

\emph{Elevation.} A uniform error $\delta$ raises a point of flat ground by $\delta\rho$. The new scan differs
from the map by $-\Delta s\,\delta\,\partial_x\rho=-\Delta s\,\delta\cos\alpha$ in height, and a tilt
$\Delta\theta$ about the lateral axis changes the height by $\Delta\theta\,x$. Least squares gives
$\Delta\theta=\delta\,\Delta s\,\sum x\cos\alpha/\sum x^2
=\delta\,\Delta s\,\langle\rho\cos^2\alpha\rangle/\langle\rho^2\cos^2\alpha\rangle$, which is
$\delta\,\Delta s/\bar r$ when range and azimuth are independent: (iv). By symmetry there is no tilt about the
direction of travel. $\square$

\emph{The map does not change the rate.} Let the map hold scans taken at distances $s_j$ along the path, with
weights $w_j$ that add up to one and heading errors $\psi(s_j)$. A scan at $s$ is turned against each of them by
$g\,(s-s_j)$, with $g=\varepsilon_c/\bar r$, thus
$\psi(s)=\sum_j w_j[\psi(s_j)+g\,(s-s_j)]$. The solution that starts at zero is $\psi(s)=g\,s$, for any
weights. Therefore, a longer map does not slow the drift, as long as the steps $s-s_j$ stay short in comparison to the ranges. However, a map that
keeps the first visit of a place does hold the heading on later visits, as it happens on KITTI 06.

\emph{The numbers of \cref{sect:azimuth.gain}} come from the same least-squares problem, solved without the
assumptions of balance and symmetry, that is, over the points of a real scan, with a rigid motion of six degrees of freedom, and with the residuals either
of the points or along the normals of local planes (12 neighbors).

\section{Reading the clouds: the fit and its tests}
\label{sect:appendix.clouds}

Two LiDAR scans are paired where the vehicle comes back within \SI{10}{m} of a place with the opposite heading (150 to 180\,deg
apart). For each pair, up to 9000 points of each scan, two thirds of them on standing surfaces, are matched to
the plane of their 12 nearest neighbors in the other scan, with ranges of 4 to \SI{70}{m}, neighborhoods flatter than
\SI{4}{cm}, normals within 25\,deg, and robust weights. The relative pose of each pair is free (six
unknowns) and is eliminated from the normal equations, while the terms of the sensor are common to all the
pairs of a recording. Pose and terms are iterated until they settle (six steps), and the uncertainty of the fit is obtained by means of a
bootstrap over pairs.

The model has the two terms of Eq.~\eqref{eq:azimuth}, the same with twice the frequency, a
tangential shift of the beams, an offset of elevation, an offset of range, and the fractions of translation and rotation left in the scan.
The twice-per-turn terms come out between $-0.03$ and $+0.01$\,deg and change between recordings, and the tangential shift does not repeat either. As stated by Proposition~2, the
elevation is poorly read by these pairs.

\emph{A more complete model.} In order to evaluate the uncertainty of $c$, a second model has been fitted, which adds (i) the two terms with three periods per turn, (ii) a range error that grows with the incidence angle, and (iii) the elevation, range and azimuth of each of the 64 lasers. It gives
$c=+0.0410$, $+0.0434$ and $+0.0395$\,deg on 02, 16 and 08, and $+0.0423$ and $+0.0452$ on 0004 and 0005 of KITTI-360, with standard errors of 0.0007 to 0.0019. The mean is 0.042\,deg, in comparison to the 0.035 of \cref{tab:clouds}. Three tests support this model. First, when it is fitted to half of the pairs, it explains the
other half better than the former model in the five recordings. Secondly, on 40 simulated streets, seen with the beams of this LiDAR and with known errors, its error in $c$ is under 0.0005\,deg in the six cases that we tried, while the former model falls short by 0.005\,deg if there is a
cosine term of $-0.005$\,deg with three periods per turn. Thirdly, 0.020\,deg added to the clouds of 08 and 0004 are read as 0.0206 and 0.0194. Besides, its five values are closer to each other, with a standard deviation of 0.002\,deg instead of 0.004. On the other hand, street crossings, which
see the surfaces under other angles, were not conclusive: the means over seven sequences are $0.037\pm0.005$\,deg with the more complete model and $0.032\pm0.005$ with the former one. Regarding the cause of the difference, on the clouds of 08 and 0004 the third harmonic explains only about 0.002\,deg, hence most of it comes from the errors of each laser and from the incidence angle.

\begin{figure}[t]
\centering
\includegraphics{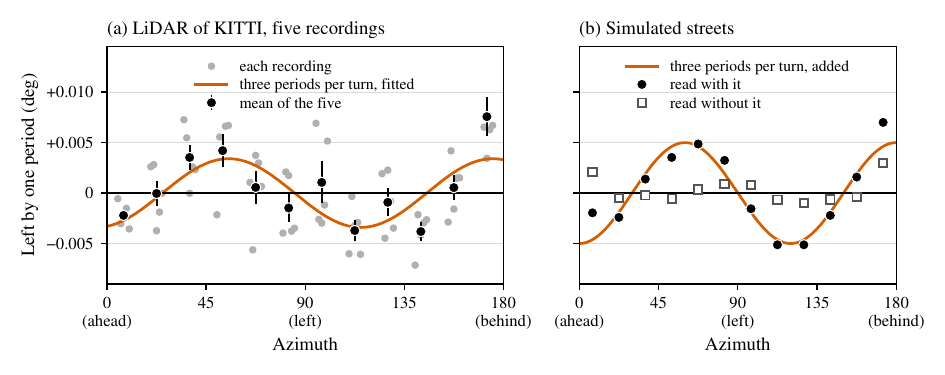}
\caption{What is left of the correction of the azimuth after removing one period per turn, with the more complete model and a free shape. (a) The five recordings of \cref{tab:clouds}, and their mean with its standard error. (b) Two controls on simulated streets, with and without a cosine term of $-0.005$\,deg with three periods per turn. Opposite passes only see half a
turn, since the other half has the same values with the opposite sign.}
\label{fig:third}
\end{figure}

\emph{The third harmonic.} In order to verify that this term is not an artifact of the model, the odd harmonics have been replaced by a free function of the azimuth, in bins of 15\,deg, while keeping the errors of each laser and the incidence angle. \Cref{fig:third} shows what is left in the bins after removing one period per turn. In the mean of the
five recordings, it follows a curve with three periods per turn, which explains 55\% of it, with a cosine term of $-0.0030\pm0.0005$\,deg (standard error over recordings). By recording, this term is $-0.0014\pm0.0009$\,deg on 02, which has half as many pairs, and between $-0.0029$ and $-0.0040$ on the others. On simulated streets, we obtain
$-0.0050$\,deg if a term of $-0.005$ is added, and $-0.0004$ without it. Note that the bins next to 0 and 180\,deg have an error of their own, of 0.002 to 0.003\,deg. A fifth harmonic may also exist, but it is not proven ($-0.0024\pm0.0010$\,deg). On the other hand, the term with one period per turn does not depend on the shape that is assumed: the free
function gives $c$ between 0.039 and 0.045\,deg, with a mean of 0.042.

We also used pairs of scans \SI{10}{m} apart in the same direction, which exist on every sequence. They are a weaker
test, since the free pose absorbs most of the change, and one sequence is worth only about $\pm0.03$\,deg. Over the
22 sequences of the benchmark, their mean is $c=+0.029\pm0.007$\,deg, positive on 19 of them. The three others are two highways and a track in a wood.

Finally, the change between two days was read from scans of one street taken in the same direction on
2011-09-30 (sequence 07) and 2011-10-03 (sequence 00), obtaining $+0.0022\pm0.0019$\,deg from 50 pairs. Two controls within
one day, whose answer should be zero, give $+0.0003\pm0.0010$ and $-0.0041\pm0.0008$, hence the real accuracy of such a difference is
about 0.005\,deg.

\section{The odometry of KITTI-360}
\label{sect:appendix.kitti360}

MOLA-LO has been run on the raw LiDAR scans of drives 0003 and 0007, which are fast roads, and 0004, streets with many revisits, for
which the local map was limited to \SI{60}{m} such that it does not hold the heading. Since MOLA-LO has no IMU here, it removes the motion of the car from each raw scan with a speed of its own. That of its motion model is filtered, and lags when the car brakes or speeds up, hence in these runs we use the speed between the last two registered scans instead. (This option is not in the public software, and the change of its source is an ancillary file.)

\Cref{tab:kitti360} gives
the correction at which the drift is zero, from the line through three corrections. The starts differ in one noise parameter of the motion model, by 10\%. The ground truth of this dataset also comes from a
GPS/INS. Its positions carry the map projection of \cref{sect:reference.projection}, which we undo, and we use only the stretches where the accuracy that it reports is better than a limit. Note that the runs need the time of
each point: the reader of the dataset that we used gave wrong times to nearly all the points until its version of
2026-12-29, and all the runs here were made with the corrected one.

\emph{What has changed since the first version of this article.} The first version took the positions as projected and the scans compensated at the filtered speed, and gave gains of 3 to 10\%. With the projection undone and the filtered speed, the gains are 3 to 11\%, and none on 0007 with the
stricter limit. With the speed of the last step, they are larger in the six rows of \cref{tab:kitti360}, and the correction that stops the drift of 0004 goes up by 0.006\,deg, closer to the $+0.039$ of its clouds. Both sets are available in the ancillary files.

\begin{table}[t]
\centering
\caption{Results of MOLA-LO on KITTI-360, mean of three starts, with the map projection of the ground truth undone. Limit: worst position accuracy accepted, as
reported by the GPS/INS. Zero drift: correction at which the heading drift is zero, against the attitude of the
ground truth and from its positions. The starts differ by up to 0.003\,deg. Error: translation error of the KITTI benchmark with the opposite correction, without and with it.}
\label{tab:kitti360}
\scriptsize
\input{tables/kitti360}
\end{table}

\section{The azimuth correction, per sequence}
\label{sect:appendix.azimuthseq}

\begin{table}[h]
\centering
\caption{Heading drift and APE of the seven setups on KITTI's raw recordings, as recorded and with the corrections
$+c$ and $-c$. The elevation is corrected in the three. --: the setup does not complete the sequence in the three arms. The values are over three starts of each run: mean of the drift, geometric mean of the APE.}
\label{tab:azimuth_seq}
\scriptsize
\setlength{\tabcolsep}{4pt}
\input{tables/azimuth_seq}
\end{table}

%% file: tables/kitti360.tex
\begin{tabular}{@{}lrrrrrrr@{}}
\toprule
 & Corrections & Limit & \multicolumn{2}{c}{Zero drift (deg)} & \multicolumn{3}{c}{Error (\%)} \\
\cmidrule(lr){4-5}\cmidrule(l){6-8}
Drive & (deg) & (m) & attitude & positions & opposite & none & corrected \\
\midrule
0003 & $-0.030$, 0, $+0.030$ & 0.05 & $+0.036$ & $+0.039$ & 0.267 & 0.237 & 0.225 \\
 &  & 0.10 & $+0.026$ & $+0.034$ & 0.303 & 0.228 & 0.212 \\
0004 & $-0.030$, 0, $+0.040$ & 0.05 & $+0.037$ & $+0.030$ & 0.275 & 0.202 & 0.163 \\
 &  & 0.10 & $+0.035$ & $+0.027$ & 0.276 & 0.204 & 0.164 \\
0007 & $-0.030$, 0, $+0.030$ & 0.05 & $+0.024$ & $+0.017$ & 0.292 & 0.259 & 0.255 \\
 &  & 0.10 & $+0.032$ & $+0.024$ & 0.376 & 0.317 & 0.292 \\
\bottomrule
\end{tabular}

%% file: tables/azimuth_seq.tex
\begin{tabular}{@{}llrrrrrrrrr@{}}
\toprule
Method & Arm & 00 & 01 & 02 & 04 & 05 & 06 & 07 & 09 & 10 \\
\midrule
\multicolumn{11}{@{}l}{\emph{Heading drift (deg/km)}} \\
CIO-LIO & recorded & -- & -- & $-1.08$ & -- & $-0.82$ & -- & $-1.01$ & $+0.23$ & $-0.94$ \\
 & $+c$ & -- & -- & $-0.19$ & -- & $+0.28$ & -- & $-0.05$ & $+1.17$ & $-0.47$ \\
 & $-c$ & -- & -- & $-1.90$ & -- & $-1.90$ & -- & $-2.05$ & $-0.67$ & $-1.59$ \\
DLIO & recorded & -- & $-0.22$ & -- & -- & -- & $+0.04$ & $-0.85$ & $-1.02$ & $-1.16$ \\
 & $+c$ & -- & $+0.64$ & -- & -- & -- & $-0.00$ & $+0.25$ & $+0.18$ & $+0.08$ \\
 & $-c$ & -- & $-1.12$ & -- & -- & -- & $+0.06$ & $-1.92$ & $-2.24$ & $-2.39$ \\
FAST-LIO2 & recorded & -- & -- & -- & $-0.42$ & -- & $+0.06$ & $-0.59$ & $-0.65$ & $-0.11$ \\
 & $+c$ & -- & -- & -- & $+0.85$ & -- & $-0.01$ & $+0.32$ & $+0.32$ & $+0.71$ \\
 & $-c$ & -- & -- & -- & $-0.90$ & -- & $+0.14$ & $-1.54$ & $-1.61$ & $-1.16$ \\
GLIM & recorded & $-1.02$ & $-0.56$ & $-1.03$ & $-0.24$ & $-1.14$ & $-0.32$ & $-0.66$ & $-0.89$ & $-1.20$ \\
 & $+c$ & $-0.13$ & $+0.24$ & $-0.18$ & $+0.64$ & $-0.02$ & $+0.51$ & $+0.38$ & $+0.09$ & $-0.02$ \\
 & $-c$ & $-1.73$ & $-1.33$ & $-1.91$ & $-1.35$ & $-2.29$ & $-1.06$ & $-1.58$ & $-1.90$ & $-2.27$ \\
MOLA-LIO-CV & recorded & $-1.05$ & $-0.76$ & $-1.04$ & $-0.18$ & $-0.69$ & $-0.12$ & $-0.53$ & $-0.92$ & $-1.19$ \\
 & $+c$ & $-0.09$ & $+0.04$ & $-0.15$ & $+0.89$ & $+0.06$ & $+0.15$ & $+0.60$ & $+0.16$ & $-0.05$ \\
 & $-c$ & $-2.00$ & $-1.57$ & $-1.94$ & $-1.23$ & $-2.17$ & $-0.40$ & $-1.64$ & $-2.00$ & $-2.41$ \\
KISS-ICP & recorded & $-1.66$ & $-0.94$ & $-1.88$ & $-1.36$ & $-1.41$ & $-0.83$ & $-1.10$ & $-1.49$ & $-1.61$ \\
 & $+c$ & $-0.93$ & $-0.29$ & $-1.18$ & $-0.58$ & $-0.52$ & $-0.20$ & $-0.22$ & $-0.61$ & $-0.90$ \\
 & $-c$ & $-2.37$ & $-1.59$ & $-2.57$ & $-2.23$ & $-2.33$ & $-1.48$ & $-2.01$ & $-2.36$ & $-2.74$ \\
MOLA-LO & recorded & $-1.01$ & $-0.63$ & $-1.04$ & $-0.41$ & $-0.53$ & $+0.01$ & $-0.62$ & $-0.62$ & $-0.83$ \\
 & $+c$ & $-0.15$ & $+0.18$ & $-0.18$ & $+0.56$ & $+0.16$ & $+0.27$ & $+0.26$ & $+0.40$ & $+0.26$ \\
 & $-c$ & $-1.86$ & $-1.40$ & $-1.85$ & $-1.37$ & $-1.46$ & $-0.29$ & $-1.59$ & $-1.61$ & $-1.89$ \\
\midrule
\multicolumn{11}{@{}l}{\emph{APE (m)}} \\
CIO-LIO & recorded & -- & -- & 11.15 & -- & 13.07 & -- & 0.35 & 1.71 & 1.77 \\
 & $+c$ & -- & -- & 9.19 & -- & 10.34 & -- & 0.24 & 3.16 & 1.63 \\
 & $-c$ & -- & -- & 15.13 & -- & 14.58 & -- & 0.65 & 2.21 & 1.95 \\
DLIO & recorded & -- & 1.87 & -- & -- & -- & 0.35 & 0.43 & 2.02 & 0.91 \\
 & $+c$ & -- & 3.12 & -- & -- & -- & 0.35 & 0.28 & 1.25 & 0.62 \\
 & $-c$ & -- & 3.98 & -- & -- & -- & 0.36 & 0.72 & 4.70 & 1.38 \\
FAST-LIO2 & recorded & -- & -- & -- & 0.25 & -- & 0.32 & 0.55 & 1.60 & 0.72 \\
 & $+c$ & -- & -- & -- & 0.27 & -- & 0.32 & 0.45 & 1.94 & 0.75 \\
 & $-c$ & -- & -- & -- & 0.24 & -- & 0.34 & 0.80 & 3.36 & 0.94 \\
GLIM & recorded & 4.42 & 2.16 & 7.25 & 0.24 & 1.66 & 0.42 & 0.42 & 1.62 & 0.94 \\
 & $+c$ & 1.35 & 1.86 & 1.94 & 0.27 & 0.35 & 0.52 & 0.32 & 1.01 & 0.65 \\
 & $-c$ & 6.78 & 4.23 & 13.47 & 0.25 & 3.34 & 0.97 & 0.64 & 3.86 & 1.34 \\
MOLA-LIO-CV & recorded & 4.59 & 2.16 & 7.19 & 0.24 & 1.22 & 0.31 & 0.38 & 1.61 & 0.92 \\
 & $+c$ & 1.30 & 1.46 & 1.47 & 0.26 & 0.31 & 0.31 & 0.29 & 1.21 & 0.66 \\
 & $-c$ & 8.12 & 4.63 & 13.48 & 0.23 & 3.20 & 0.50 & 0.65 & 3.96 & 1.38 \\
KISS-ICP & recorded & 6.51 & 3.10 & 14.15 & 0.24 & 2.82 & 0.80 & 0.58 & 2.79 & 1.17 \\
 & $+c$ & 4.06 & 2.13 & 9.82 & 0.23 & 1.88 & 0.39 & 0.36 & 1.55 & 0.95 \\
 & $-c$ & 9.21 & 4.95 & 18.95 & 0.27 & 4.07 & 1.34 & 0.84 & 4.59 & 1.61 \\
MOLA-LO & recorded & 4.55 & 1.92 & 7.92 & 0.26 & 1.03 & 0.33 & 0.36 & 1.05 & 0.84 \\
 & $+c$ & 1.65 & 1.93 & 2.11 & 0.28 & 0.48 & 0.37 & 0.27 & 1.76 & 0.66 \\
 & $-c$ & 7.72 & 4.27 & 13.62 & 0.26 & 2.42 & 0.47 & 0.63 & 3.11 & 1.21 \\
\bottomrule
\end{tabular}

%% file: main.bbl
% Generated by IEEEtranN.bst, version: 1.14 (2015/08/26)
\begin{thebibliography}{40}
\providecommand{\natexlab}[1]{#1}
\providecommand{\url}[1]{#1}
\csname url@samestyle\endcsname
\providecommand{\newblock}{\relax}
\providecommand{\bibinfo}[2]{#2}
\providecommand{\BIBentrySTDinterwordspacing}{\spaceskip=0pt\relax}
\providecommand{\BIBentryALTinterwordstretchfactor}{4}
\providecommand{\BIBentryALTinterwordspacing}{\spaceskip=\fontdimen2\font plus
\BIBentryALTinterwordstretchfactor\fontdimen3\font minus
  \fontdimen4\font\relax}
\providecommand{\BIBforeignlanguage}[2]{{%
\expandafter\ifx\csname l@#1\endcsname\relax
\typeout{** WARNING: IEEEtranN.bst: No hyphenation pattern has been}%
\typeout{** loaded for the language `#1'. Using the pattern for}%
\typeout{** the default language instead.}%
\else
\language=\csname l@#1\endcsname
\fi
#2}}
\providecommand{\BIBdecl}{\relax}
\BIBdecl

\bibitem[Geiger et~al.(2012)Geiger, Lenz, and Urtasun]{geiger2012kitti}
A.~Geiger, P.~Lenz, and R.~Urtasun, ``Are we ready for autonomous driving? {The
  KITTI} vision benchmark suite,'' in \emph{{IEEE Conference on Computer Vision
  and Pattern Recognition (CVPR)}}, 2012, pp. 3354--3361.

\bibitem[Deschaud(2018)]{deschaud2018imls}
J.-E. Deschaud, ``{IMLS-SLAM}: Scan-to-model matching based on {3D} data,'' in
  \emph{{2018 IEEE International Conference on Robotics and Automation
  (ICRA)}}.\hskip 1em plus 0.5em minus 0.4em\relax IEEE, 2018, pp. 2480--2485.

\bibitem[Dellenbach et~al.(2022)Dellenbach, Deschaud, Jacquet, and
  Goulette]{dellenbach2022ct}
P.~Dellenbach, J.-E. Deschaud, B.~Jacquet, and F.~Goulette, ``{CT-ICP:
  Real-time elastic LiDAR odometry with loop closure},'' in \emph{{2022
  International Conference on Robotics and Automation (ICRA)}}.\hskip 1em plus
  0.5em minus 0.4em\relax IEEE, 2022, pp. 5580--5586.

\bibitem[Vizzo et~al.(2023)Vizzo, Guadagnino, Mersch, Wiesmann, Behley, and
  Stachniss]{vizzo2023kissicp}
I.~Vizzo, T.~Guadagnino, B.~Mersch, L.~Wiesmann, J.~Behley, and C.~Stachniss,
  ``{KISS-ICP}: In defense of point-to-point {ICP} -- simple, accurate, and
  robust registration if done the right way,'' \emph{IEEE Robotics and
  Automation Letters}, vol.~8, no.~2, pp. 1029--1036, 2023.

\bibitem[Blanco-Claraco(2026{\natexlab{a}})]{blanco2026bend}
J.~L. Blanco-Claraco, ``The bend is in the data: Apparent beam elevation
  offsets in six public {LiDAR} datasets, estimated from gravity,''
  arXiv:2612.28101, 2026.

\bibitem[Zhong(2026)]{zhong2026level}
L.~Zhong, ``{LEVEL}: Calibrating the {LiDAR} elevation offset to suppress
  vertical drift in {LiDAR} odometry,'' arXiv:2612.34621, 2026.

\bibitem[Zhong et~al.(2026)Zhong, Li, and Chen]{zhong2026gravity}
L.~Zhong, B.~Li, and G.~Chen, ``Gravity-anchored tilt correction: A plug-in
  layer that suppresses height drift in {LiDAR}-inertial odometry,''
  arXiv:2612.44508, 2026.

\bibitem[Chow et~al.(2013)Chow, Lichti, Glennie, and
  Hartzell]{chow2013improvements}
J.~Chow, D.~Lichti, C.~Glennie, and P.~Hartzell, ``Improvements to and
  comparison of static terrestrial {LiDAR} self-calibration methods,''
  \emph{Sensors}, vol.~13, no.~6, pp. 7224--7249, 2013.

\bibitem[Muralikrishnan et~al.(2015)Muralikrishnan, Ferrucci, Sawyer, Gerner,
  Lee, Blackburn, Phillips, Petrov, Yakovlev, Astrelin, Milligan, and
  Palmateer]{muralikrishnan2015volumetric}
B.~Muralikrishnan, M.~Ferrucci, D.~Sawyer, G.~Gerner, V.~Lee, C.~Blackburn,
  S.~Phillips, P.~Petrov, Y.~Yakovlev, A.~Astrelin, S.~Milligan, and
  J.~Palmateer, ``Volumetric performance evaluation of a laser scanner based on
  geometric error model,'' \emph{Precision Engineering}, vol.~40, pp. 139--150,
  2015.

\bibitem[Chow et~al.(2010)Chow, Teskey, and Lichti]{chow2010trimble}
J.~C.~K. Chow, W.~F. Teskey, and D.~D. Lichti, ``Self-calibration and
  evaluation of the {Trimble GX} terrestrial laser scanner,'' in
  \emph{International Archives of Photogrammetry, Remote Sensing and Spatial
  Information Sciences, Vol. XXXVIII, Part 1}, 2010,
  \url{https://www.isprs.org/proceedings/XXXVIII/part1/08/08_04_Paper_63.pdf}.

\bibitem[Song et~al.(2019)Song, Xie, and Han]{song2019angle}
Y.~Song, F.~Xie, and X.~Han, ``{LiDAR} angle calibration method, device,
  terminal equipment and storage medium (in {Chinese}),'' Chinese Patent CN
  110568423, Guangzhou WeRide Technology Co., Ltd., 2019, filed September 10,
  2019; published December 13, 2019. Title translated by us.

\bibitem[Yan(2026)]{yan2026encoder}
Z.~Yan, ``Rotary encoder calibration,'' U.S. Patent 12,529,581 B2, GM Cruise
  Holdings LLC, 2026.

\bibitem[Liu and Du(2023)]{liu2023intrinsic}
X.~Liu and X.~Du, ``Method for simultaneous mapping and intrinsic calibration
  of a {LiDAR} on a moving carrier (in {Chinese}),'' Chinese Patent CN
  116413706, Zhejiang University, 2023, filed December 13, 2022; published July
  11, 2023. Title translated by us.

\bibitem[{Phoenix LiDAR Systems}(2025)]{phoenix2025encoder}
{Phoenix LiDAR Systems}, ``{SpatialExplorer} user manual: Lidar calibration
  settings,''
  \url{https://docs.phoenixlidar.com/spatialexplorer-8-and-9/user-interface/windows/project/rover/lidars/lidar-calibration-settings},
  2025, year of the oldest archived copy that was checked, April 26, 2025.

\bibitem[Glennie and Lichti(2011)]{glennie2011temporal}
C.~Glennie and D.~D. Lichti, ``Temporal stability of the {Velodyne HDL-64E S2}
  scanner for high accuracy scanning applications,'' \emph{Remote Sensing},
  vol.~3, no.~3, pp. 539--553, 2011.

\bibitem[Glennie and Hartzell(2020)]{glennie2020accuracy}
C.~L. Glennie and P.~J. Hartzell, ``Accuracy assessment and calibration of
  low-cost autonomous {LIDAR} sensors,'' \emph{The International Archives of
  the Photogrammetry, Remote Sensing and Spatial Information Sciences}, vol.
  XLIII-B1-2020, pp. 371--376, 2020.

\bibitem[Glennie and Lichti(2010)]{glennie2010hdl64}
C.~Glennie and D.~D. Lichti, ``Static calibration and analysis of the {Velodyne
  HDL-64E S2} for high accuracy mobile scanning,'' \emph{Remote Sensing},
  vol.~2, no.~6, pp. 1610--1624, 2010.

\bibitem[Muhammad and Lacroix(2010)]{muhammad2010calibration}
N.~Muhammad and S.~Lacroix, ``Calibration of a rotating multi-beam lidar,'' in
  \emph{{Proc. IEEE/RSJ Int. Conf. on Intelligent Robots and Systems (IROS)}},
  2010, pp. 5648--5653.

\bibitem[Atanacio-Jim{\'e}nez et~al.(2011)Atanacio-Jim{\'e}nez,
  Gonz{\'a}lez-Barbosa, Hurtado-Ramos, Ornelas-Rodr{\'i}guez,
  Jim{\'e}nez-Hern{\'a}ndez, Garc{\'i}a-Ramirez, and
  Gonz{\'a}lez-Barbosa]{atanacio2011lidar}
G.~Atanacio-Jim{\'e}nez, J.-J. Gonz{\'a}lez-Barbosa, J.~B. Hurtado-Ramos, F.~J.
  Ornelas-Rodr{\'i}guez, H.~Jim{\'e}nez-Hern{\'a}ndez, T.~Garc{\'i}a-Ramirez,
  and R.~Gonz{\'a}lez-Barbosa, ``{LIDAR} {Velodyne} {HDL-64E} calibration using
  pattern planes,'' \emph{International Journal of Advanced Robotic Systems},
  vol.~8, no.~5, pp. 70--82, 2011.

\bibitem[Glennie(2012)]{glennie2012kinematic}
C.~Glennie, ``Calibration and kinematic analysis of the {Velodyne HDL-64E S2}
  lidar sensor,'' \emph{Photogrammetric Engineering \& Remote Sensing},
  vol.~78, no.~4, pp. 339--347, 2012.

\bibitem[Levinson and Thrun(2014)]{levinson2014unsupervised}
J.~Levinson and S.~Thrun, ``Unsupervised calibration for multi-beam lasers,''
  in \emph{{Experimental Robotics: The 12th International Symposium on
  Experimental Robotics}}, ser. Springer Tracts in Advanced Robotics.\hskip 1em
  plus 0.5em minus 0.4em\relax Springer, 2014, vol.~79, pp. 179--193.

\bibitem[Lu(2025)]{lu2025lidar}
D.~L. Lu, ``All about automotive lidar,'' Main Street Autonomy, web article,
  August 29, 2025.
  \url{https://mainstreetautonomy.com/blog/2025-08-29-all-about-automotive-lidar/},
  2025, section 6.6, Encoder physical offset. Archived copy:
  \url{https://web.archive.org/web/20251005181734/https://mainstreetautonomy.com/blog/2025-08-29-all-about-automotive-lidar/}.

\bibitem[Laconte et~al.(2019)Laconte, Desch{\^e}nes, Labussi{\`e}re, and
  Pomerleau]{laconte2019bias}
J.~Laconte, S.-P. Desch{\^e}nes, M.~Labussi{\`e}re, and F.~Pomerleau, ``Lidar
  measurement bias estimation via return waveform modelling in a context of
  {3D} mapping,'' in \emph{{International Conference on Robotics and Automation
  (ICRA)}}, 2019, pp. 8100--8106.

\bibitem[Zhang et~al.(2021)Zhang, Jiang, Sun, Liu, Shao, Xiao, and
  Yang]{zhang2021intrinsic}
X.~Zhang, K.~Jiang, K.~Sun, M.~Liu, Z.~Shao, P.~Xiao, and D.~Yang, ``Intrinsic
  parameters modeling for {LiDAR} and point cloud correction method,''
  \emph{Automotive Engineering}, vol.~43, no.~8, pp. 1228--1237, 2021, in
  Chinese.

\bibitem[Tang et~al.(2018)Tang, Yoon, Pomerleau, and Barfoot]{tang2018bias}
T.~Y. Tang, D.~J. Yoon, F.~Pomerleau, and T.~D. Barfoot, ``Learning a bias
  correction for {Lidar}-only motion estimation,'' in \emph{{15th Conference on
  Computer and Robot Vision (CRV)}}, 2018, pp. 166--173.

\bibitem[Geiger et~al.(2013)Geiger, Lenz, Stiller, and
  Urtasun]{geiger2013vision}
A.~Geiger, P.~Lenz, C.~Stiller, and R.~Urtasun, ``Vision meets robotics: The
  {KITTI} dataset,'' \emph{The International Journal of Robotics Research},
  vol.~32, no.~11, pp. 1231--1237, 2013.

\bibitem[{IEEE DataPort}(n.d.)]{kitticorrected}
{IEEE DataPort}, ``Corrected {KITTI} odometry {GNSS} trajectories (sequences
  00/02/05/08/09),'' Public dataset,
  \url{https://ieee-dataport.org/documents/corrected-kitti-odometry-gnss-trajectories-sequences-0002050809},
  n.d.

\bibitem[{rsasaki0109}(2026)]{calibrex2026kitti}
{rsasaki0109}, ``{Calibrex}: {KITTI} {LiDAR}-vehicle rotation,''
  \url{https://github.com/rsasaki0109/Calibrex/blob/main/docs/benchmarks/kitti_lidar_vehicle.md},
  2026, public software, page of September 30, 2026; not peer reviewed.

\bibitem[Cioni(2026)]{ciolio2026}
J.~Cioni, ``{CIO-LIO}: Covariance informed optimization {LiDAR}-inertial
  odometry,'' \url{https://github.com/Cionix90/cio_lio}, 2026, software;
  derived from {RKO-LIO}.

\bibitem[Chen et~al.(2023)Chen, Nemiroff, and Lopez]{chen2023dlio}
K.~Chen, R.~Nemiroff, and B.~T. Lopez, ``Direct {LiDAR}-inertial odometry:
  Lightweight {LIO} with continuous-time motion correction,'' in \emph{{IEEE
  International Conference on Robotics and Automation (ICRA)}}, 2023, pp.
  3983--3989.

\bibitem[Xu et~al.(2022)Xu, Cai, He, Lin, and Zhang]{xu2022fastlio2}
W.~Xu, Y.~Cai, D.~He, J.~Lin, and F.~Zhang, ``{FAST-LIO2}: Fast direct
  {LiDAR}-inertial odometry,'' \emph{IEEE Transactions on Robotics}, vol.~38,
  no.~4, pp. 2053--2073, 2022.

\bibitem[Koide et~al.(2024)Koide, Yokozuka, Oishi, and Banno]{koide2024glim}
K.~Koide, M.~Yokozuka, S.~Oishi, and A.~Banno, ``{GLIM}: {3D} range-inertial
  localization and mapping with {GPU}-accelerated scan matching factors,''
  \emph{Robotics and Autonomous Systems}, vol. 179, p. 104750, 2024.

\bibitem[Blanco-Claraco(2026{\natexlab{b}})]{blanco2026molalio}
J.~L. Blanco-Claraco, ``{MOLA-LIO}: {LiDAR}-inertial odometry with a dual-layer
  local map,'' 2026, manuscript in preparation.

\bibitem[Blanco-Claraco(2025)]{blanco2025mola}
------, ``A flexible framework for accurate {LiDAR} odometry, map manipulation,
  and localization,'' \emph{The International Journal of Robotics Research},
  vol.~44, no.~9, pp. 1553--1599, 2025.

\bibitem[Liao et~al.(2023)Liao, Xie, and Geiger]{liao2023kitti360}
Y.~Liao, J.~Xie, and A.~Geiger, ``{KITTI-360}: A novel dataset and benchmarks
  for urban scene understanding in {2D} and {3D},'' \emph{{IEEE} Transactions
  on Pattern Analysis and Machine Intelligence}, vol.~45, no.~3, pp.
  3292--3310, 2023.

\bibitem[Cvi{\v{s}}i{\'c} et~al.(2023)Cvi{\v{s}}i{\'c}, Markovi{\'c}, and
  Petrovi{\'c}]{cvisic2023soft2}
I.~Cvi{\v{s}}i{\'c}, I.~Markovi{\'c}, and I.~Petrovi{\'c}, ``{SOFT2}: Stereo
  visual odometry for road vehicles based on a point-to-epipolar-line metric,''
  \emph{IEEE Transactions on Robotics}, vol.~39, no.~1, pp. 273--288, 2023.

\bibitem[Cvi{\v{s}}i{\'c} et~al.(2021{\natexlab{a}})Cvi{\v{s}}i{\'c},
  Markovi{\'c}, and Petrovi{\'c}]{cvisic2021recalibrating}
------, ``Recalibrating the {KITTI} dataset camera setup for improved odometry
  accuracy,'' in \emph{European Conference on Mobile Robots (ECMR)}, 2021, pp.
  1--6.

\bibitem[Cvi{\v{s}}i{\'c} et~al.(2021{\natexlab{b}})Cvi{\v{s}}i{\'c},
  Markovi{\'c}, and Petrovi{\'c}]{kittical2021}
------, ``kittical: calibration file of the {KITTI} cameras,''
  \url{https://bitbucket.org/unizg-fer-lamor/kittical}, 2021.

\bibitem[Bhandari et~al.(2024)Bhandari, Phillips, and
  McAree]{bhandari2024simple}
V.~Bhandari, T.~G. Phillips, and P.~R. McAree, ``Minimal configuration point
  cloud odometry and mapping,'' \emph{The International Journal of Robotics
  Research}, vol.~43, no.~11, pp. 1831--1850, 2024.

\bibitem[Blanco-Claraco(2026{\natexlab{c}})]{lidarbagcorrection}
J.~L. Blanco-Claraco, ``lidar\_bag\_correction: Write copies of {ROS}~1/{ROS}~2
  recordings with the {LiDAR} beam elevations corrected,''
  \url{https://github.com/MOLAorg/lidar_bag_correction}, Dec. 2026, first
  published December 6, 2026; azimuth correction added on December 29, 2026.

\end{thebibliography}
